%% file: main.tex
\documentclass[10pt,twocolumn,letterpaper]{article}
\usepackage[T1]{fontenc}
\usepackage{textcomp}

\usepackage{cvpr}              
\usepackage{booktabs}
\usepackage{graphicx}
\usepackage{amssymb}
\usepackage{multirow}
\usepackage{xcolor}
\usepackage{colortbl}
\usepackage{tabularx}
\usepackage{pifont}
\usepackage{fvextra}
\usepackage[most]{tcolorbox}
\usepackage{float}

\newtcblisting{promptbox}[1]{
    enhanced,
    breakable,
    listing only,
    colback=black!2,
    colframe=black!35,
    colbacktitle=black!8,
    coltitle=black,
    boxrule=0.5pt,
    arc=1mm,
    left=2mm,
    right=2mm,
    top=1.5mm,
    bottom=1.5mm,
    fonttitle=\bfseries\footnotesize,
    title={#1},
    before skip=6pt,
    after skip=10pt,
    listing options={
        basicstyle=\ttfamily\footnotesize,
        breaklines=true,
        breakatwhitespace=false,
        breakindent=0pt,
        columns=fullflexible,
        keepspaces=true,
        showstringspaces=false
    }
}

\input{math_commands}

\definecolor{cvprblue}{rgb}{0.21,0.49,0.74}
\usepackage[pagebackref,breaklinks,colorlinks,allcolors=cvprblue]{hyperref}

\def\confName{CVPR}
\def\confYear{2027}

\title{Towards Everyday Egocentric Assistants: \\Benchmarking Memory Across Recurring Daily Experiences}

\author{
Juhyun Park$^{1,2}$ \quad
Hyunjun Jang$^{2}$ \quad
Seungwon Lim$^{2}$ \quad
Sunghwan Kim$^{2}$ \quad
Junhee Cho$^{2}$ \\[3pt]
Dongwook Choi$^{2}$ \quad
Minseok Kang$^{2}$ \quad
Dongha Lee$^{2}$ \quad
Jinyoung Yeo$^{2\dagger}$ \\[3pt]
{\small
$^{1}$School of Electrical and Electronic Engineering, Yonsei University \quad
$^{2}$Department of Artificial Intelligence, Yonsei University}\\
{\ttfamily\small \{p3hyun2, jinyeo\}@yonsei.ac.kr}
}

\begin{document}
\twocolumn[{%
\renewcommand\twocolumn[1][]{#1}%
\maketitle
\input{figures_tex/overview}
}]
\begingroup
\renewcommand{\thefootnote}{\ensuremath{\dagger}}
\footnotetext{Corresponding author.}
\endgroup
\input{section/0_abstract}    
\input{section/1_intro}

\input{section/2_pre}
\input{section/3_ours}

\input{section/4_results}
\input{section/5_analysis}
\input{section/6_conclusion}

\input{section/7_llm_usage}


{
    \small
    \bibliographystyle{ieeenat_fullname}
    \bibliography{main}
}

\input{section/suppl/a_limitation}
\input{section/suppl/b_benchmark}
\input{section/suppl/c_implementation}
\input{section/suppl/d_analysis}

\end{document}

%% file: math_commands.tex
\usepackage{amsmath,amsfonts,bm}

\def\eqref#1{equation~\ref{#1}}

\def\1{\bm{1}}

\DeclareMathAlphabet{\mathsfit}{\encodingdefault}{\sfdefault}{m}{sl}
\SetMathAlphabet{\mathsfit}{bold}{\encodingdefault}{\sfdefault}{bx}{n}

\usepackage{xcolor}

\definecolor{dummygray}{gray}{0.6}

\usepackage{xspace}

\usepackage{comment}
\newcommand{\ours}{\textsc{EgoDays}}
\newcommand{\sandbox}{\textsc{EgoSandbox}}

\definecolor{checkgreen}{HTML}{31992B}
\definecolor{crossred}{HTML}{FB3131}

\definecolor{gainGreen}{HTML}{228B22}
\definecolor{dropRed}{HTML}{D32F2F}

%% file: figures_tex/overview.tex
\begin{center}
    \centering
    \vspace{-15pt}
    \includegraphics[width=0.97\linewidth]{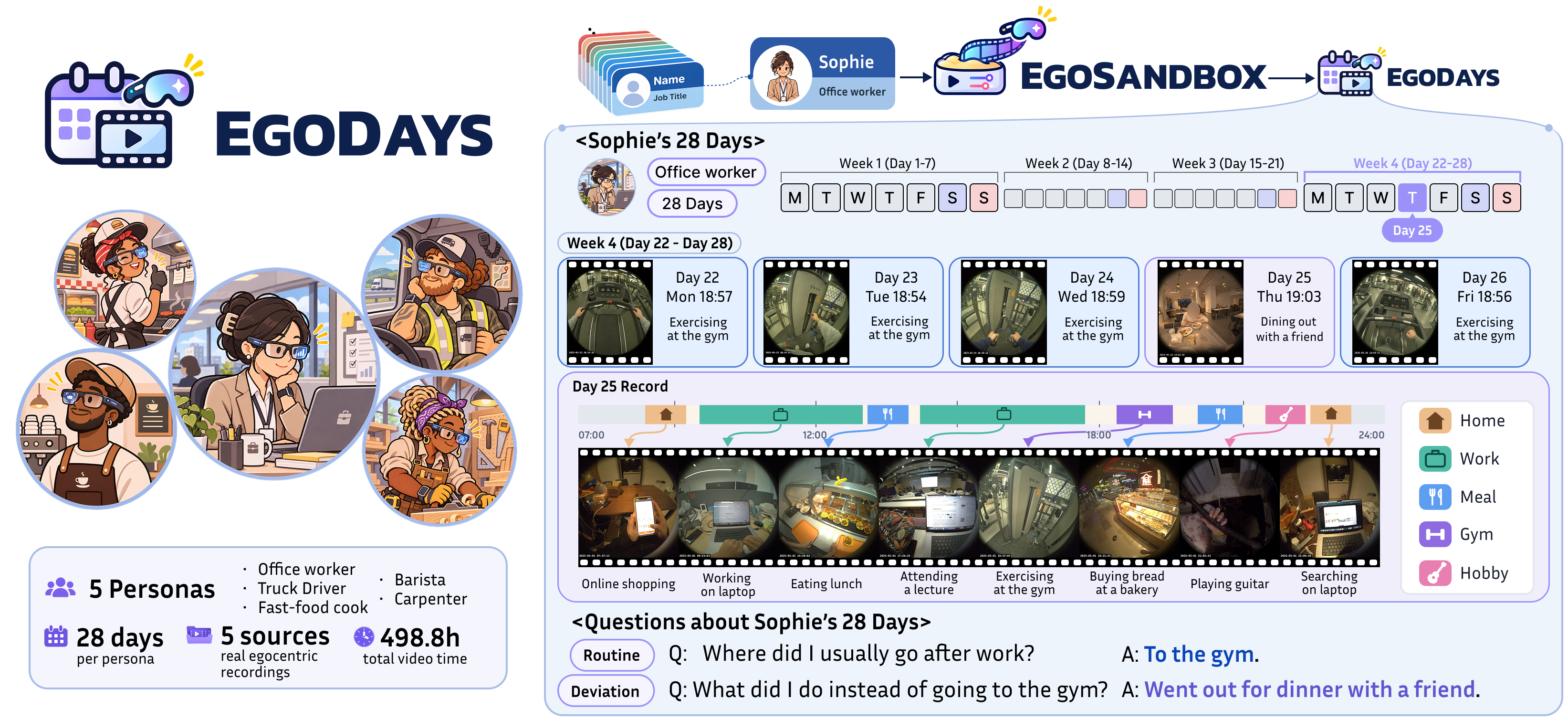  }
    \captionof{figure}{\textbf{Overview of \ours{} and \sandbox{}.} \sandbox{} is a reusable environment that takes an user profile and a desired number of days as input and generates personal egocentric video histories with accompanying question--answer pairs. \ours{} is a benchmark built with \sandbox{}, covering five personas over 28 days each and totaling 498.8 hours of video. Using both, we aim to test whether memory methods can recognize daily routines and detect deviations as similar days accumulate.}
    \label{fig:overview}
\end{center}
\vspace{0.7em}

%% file: section/0_abstract.tex
\begin{abstract}

Powered by multimodal large language models, egocentric assistants on smart glasses promise to extend human memory by recalling details of daily life that people have forgotten.
Yet everyday life is full of familiar routines whose details change from day to day.
An assistant must distinguish these similar experiences and recall the right one when needed.
Existing benchmarks rely on recorded histories, whose routines are fixed and which are costly to extend, leaving a key question open: can memory methods recognize daily routines and detect deviations as similar days accumulate?
To answer it, we present \sandbox{}, a scalable framework that composes multi-day egocentric histories from existing recordings according to configurable schedules and automatically generates grounded question--answer pairs.
With it, we build \ours{}, a benchmark that follows five profiles for 28 days each and contains 1,000 questions.
Experiments show that the best memory method reaches only 43.4\% accuracy, versus 77.7\% with the evidence frames given.
Further analysis reveals that memory methods struggle to identify the right day among many similar ones, even when relevant evidence is retained.
We hope \sandbox{} and \ours{} open a path toward assistants that remember not only what happens every day, but also what makes each day different.
\end{abstract}

%% file: section/1_intro.tex
\section{Introduction}
\label{sec:intro}
Imagine an AI assistant that understands your everyday life: how you spend your mornings, what your typical workdays look like, and how your routines change over time.
By learning from your daily experiences, such an assistant could anticipate your needs, recognize meaningful changes in your behavior, and provide personalized support.
Recent advances in smart glasses and multimodal large language models (MLLMs), including efforts such as Meta's AI glasses~\cite{meta2024glasses} and Google's Android XR~\cite{google2025androidxr}, are bringing this possibility closer to reality.
Ultimately, these assistants could extend human memory and understanding, helping people make better-informed decisions.


A fundamental challenge for everyday AI assistants is \textbf{\textit{remembering what typically happens while distinguishing what happened differently on a particular day.}}
Everyday experiences are highly repetitive: people visit the same places and perform similar activities across days, often with subtle differences~\cite{10.1037/0022-3514.83.6.1281}.
This requires two complementary memory abilities: (i) identifying routines across recurring experiences and (ii) recognizing deviations from those routines.
Consider a user who usually visits the gym after work but has dinner with a friend on one day instead.
Answering ``what do I usually do after work?'' requires identifying the recurring gym visits, whereas ``when did I do something different from usual?'' requires identifying the usual routine and finding the day that was different (Fig.~\ref{fig:overview}).
Simply remembering the dinner is not enough; the assistant must recognize it as a departure from the user's usual routine.
We therefore ask: \textit{can existing memory systems \textbf{recognize daily routines} and \textbf{detect deviations} as experiences accumulate?}

Despite progress in egocentric memory benchmarks, it remains challenging to systematically evaluate how recurring daily experiences affect memory performance.
Recent benchmarks such as EgoLife~\cite{yang2025egolife}, EgoMonth~\cite{chen2026egomonth}, and EgoMemReason~\cite{wang2026egomemreason} have extended egocentric memory evaluation to cross-day experiences, including daily routines, recurring behaviors, and specific past events.
However, their fixed video histories make it difficult to vary how often activities repeat or when deviations occur, leaving the effects of these factors on memory performance unclear.
This motivates a testbed that reproduces realistic daily routines while allowing their repetition and deviations to be systematically controlled.

To address this need, we propose \sandbox{}, a configurable environment for constructing realistic multi-day egocentric experiences.
Given a user profile and a target number of days, \sandbox{} combines real-world time-use patterns with existing first-person videos to generate multi-day experiences and corresponding question–answer pairs.
This enables researchers to construct diverse, controllable personal histories and their evaluations at scale.
Building on \sandbox{}, we introduce \ours{}, a benchmark comprising five user profiles, each with 28 days of egocentric experiences, designed to evaluate how memory systems recognize daily routines and detect deviations as similar experiences accumulate.

Evaluating ten memory methods on \ours{}, from offline frame selection to online streaming memories, we find that they \textbf{\textit{keep what usually happens but lose what made a particular day different}}, staying near chance on deviations (at most 31.7\% vs.\ 65.2\% with GT evidence).
The difficulty lies in localizing evidence among similar days: as days accumulate, day-specific details fade from memory and usual activities take their place.
Moreover, even when the evidence is retained, the methods often fail to use it, answering only about half of such questions correctly.

Our contributions are as follows:
\begin{itemize}
    \item We present \sandbox{}, a novel \textbf{configurable environment} for constructing realistic multi-day egocentric experiences from existing videos, enabling scalable evaluation across diverse daily experiences.
    \item We introduce \ours{}, a benchmark comprising five user profiles, each \textbf{spanning 28 days}, with 1,000 question–answer pairs designed to evaluate memory systems' ability to \textbf{recognize routines and detect deviations} as similar daily experiences accumulate.
    \item We analyze where existing memory methods fail as similar days accumulate, showing that they \textbf{keep routines but lose day-specific details} and struggle to localize evidence among similar days.
\end{itemize}

%% file: section/2_pre.tex
\section{Related Work}
\label{sec:pre}

\input{table_tex/benchmark_table} 
\paragraph{Memory for long-term video.}
Long-term video memory methods differ in whether future questions are known during video processing.
Unlike offline methods that select relevant evidence given a question~\cite{tang2025adaptive,wang2025videotree}, online methods must decide what information to preserve in advance.
Some methods grow memory with the video history, storing visual representations~\cite{di2025streaming,yang2026cambrian} or hierarchical textual summaries~\cite{yang2025egolife}.
Under fixed memory budgets, others retain recent frames~\cite{shen2026simple}, sample past observations~\cite{vitter1985random}, or compress redundant visual information~\cite{song2024moviechat,he2024ma,xie2026fluxmem}.
Others learn memory strategies through training, such as organizing events~\cite{zeng2026streamforest} or updating model weights~\cite{chen2026streamttt}. 
These choices become especially important when daily experiences repeat, as memory must preserve both routines and deviations. 
Using \ours{}, we examine how these memory strategies support routine recognition and deviation detection as experiences accumulate.

\paragraph{Egocentric video benchmarks.}
Egocentric video benchmarks have expanded their scope beyond activity understanding to include long-term memory.
Existing benchmarks address video understanding~\cite{mangalam2023egoschema,chandrasegaran2024hourvideo,perrett2025hd} and task-oriented assistance~\cite{gao2026lifeeval}.
Memory-oriented benchmarks evaluate past-event retrieval and temporal relationships~\cite{grauman2022ego4d,goletto2024amego}, as well as grounded recall, long-term retention, and interference in streaming video~\cite{wang2026s,forte2026egostream,pang2026egoprobe}.
Recent work further extends memory evaluation to practical assistance across extended recordings~\cite{yan2025teleego,alam2026supermemory,huang2026apm} and recurring behaviors across multiple days~\cite{yang2025egolife,chen2026egomonth,wang2026egomemreason}. 
Beyond fixed recordings, X-LeBench~\cite{zhou2025x} constructs configurable video histories from existing clips, but does not capture routines that recur across days or weeks.
Despite these advances, existing benchmarks offer limited control over recurring routines and deviations, a gap that \ours{} addresses (Table~\ref{tab:benchmark_comparison}).

%% file: table_tex/benchmark_table.tex

\newcommand{\egoyes}{%
  \ensuremath{\checkmark}}
\newcommand{\egopart}{%
  \textcolor{black!55}{\ensuremath{\triangle}}}
\newcommand{\egono}{%
  \textcolor{black!45}{\ensuremath{\times}}}

\begin{table*}[t]
\centering
\vspace{-5pt}
\caption{
\textbf{Comparison of egocentric video memory benchmarks.}
\textbf{Source}: newly recorded (\textit{Rec.}), reused from existing datasets (\textit{Reuse}), or composed from existing clips (\textit{Comp.}).
\textbf{Span}: maximum temporal span represented by a video history.    
\textbf{Evaluated Memory}: within-day, cross-day, routine, and deviation questions.
\textbf{Controllable}: history length, routines, and exceptions configurable during history construction.
$\checkmark$ supported; $\triangle$ partially supported; $\times$ not supported; -- not reported.
}
\vspace{-5pt}
\label{tab:benchmark_comparison}

\begingroup
\footnotesize
\setlength{\tabcolsep}{4pt}
\renewcommand{\arraystretch}{1.04}

\begin{tabular*}{\textwidth}{
@{}
l
!{\extracolsep{\fill}} r
!{\extracolsep{0pt}} r r r
!{\extracolsep{\fill}} c
!{\extracolsep{0pt}} c
!{\extracolsep{\fill}} c
!{\extracolsep{0pt}} c c c
!{\extracolsep{\fill}} c
!{\extracolsep{0pt}} c c
@{}
}

\toprule

\multirow{2}{*}{\textbf{Benchmark}}
& \multicolumn{4}{c}{\textbf{Dataset Scale}}
& \multicolumn{2}{c}{\textbf{Video}}
& \multicolumn{4}{c}{\textbf{Evaluated Memory}}
& \multicolumn{3}{c}{\textbf{Controllable}} \\

\cmidrule(lr){2-5}
\cmidrule(lr){6-7}
\cmidrule(lr){8-11}
\cmidrule(l){12-14}

& \textbf{\#QAs}
& \textbf{\#Clips}
& \textbf{Size (\textit{h})}
& \textbf{Avg./Clip}
& \textbf{Source}
& \textbf{Span}
& \textbf{Within}
& \textbf{Cross}
& \textbf{Routine}
& \textbf{Deviation}
& \textbf{Len.}
& \textbf{Rout.}
& \textbf{Exc.} \\

\midrule

EgoSchema~\cite{mangalam2023egoschema}
& 5,063 & 5,063 & 250 & 3.0 \textit{min}
& \textit{Reuse} & 3 \textit{min}
& \egoyes & \egono & \egono & \egono
& \egono & \egono & \egono \\

S-EMBER~\cite{wang2026s}
& 9,448 & 3,141 & 388 & 7.4 \textit{min}
& \textit{Rec.} & 20 \textit{min}
& \egoyes & \egono & \egono & \egono
& \egono & \egono & \egono \\

HourVideo~\cite{chandrasegaran2024hourvideo}
& 12,976 & 500 & 381 & 45.7 \textit{min}
& \textit{Reuse} & 2 \textit{h}
& \egoyes & \egono & \egono & \egono
& \egono & \egono & \egono \\

X-LeBench~\cite{zhou2025x}
& 26,932 & 432 & 2,345 & 5.4 \textit{h}
& \textit{Comp.} & 1 \textit{day}
& \egoyes & \egono & \egono & \egono
& \egoyes & \egopart & \egono \\

\midrule

TeleEgo~\cite{yan2025teleego}
& 3,291 & 5 & 70+ & 14.4 \textit{h}
& \textit{Rec.} & 3 \textit{days}
& \egoyes & \egono & \egono & \egono
& \egono & \egono & \egono \\

EgoStream~\cite{forte2026egostream}
& 2,250 & -- & -- & --
& \textit{Reuse} & 7 \textit{days}
& \egoyes & \egopart & \egono & \egono
& \egono & \egono & \egono \\

EgoProbe~\cite{pang2026egoprobe}
& 2,366 & 671 & -- & --
& \textit{Reuse} & 7 \textit{days}
& \egoyes & \egopart & \egono & \egono
& \egopart & \egono & \egono \\

EgoLifeQA~\cite{yang2025egolife}
& 3,000 & 6 & 266 & 44.3 \textit{h}
& \textit{Rec.} & 7 \textit{days}
& \egoyes & \egoyes & \egoyes & \egono
& \egono & \egono & \egono \\

EgoMemReason~\cite{wang2026egomemreason}
& 500 & 6 & 266 & 44.3 \textit{h}
& \textit{Reuse} & 7 \textit{days}
& \egoyes & \egoyes & \egoyes & \egono
& \egono & \egono & \egono \\

EgoMonth~\cite{chen2026egomonth}
& 1,443 & 738 & 301 & 24.5 \textit{min}
& \textit{Rec.} & 20--120 \textit{days}
& \egoyes & \egopart & \egoyes & \egono
& \egono & \egono & \egono \\

\midrule

\textbf{\ours{}}
& \textbf{1,000}
& \textbf{5}
& \textbf{498.8}
& \textbf{99.8 \textit{h}}
& \textbf{\textit{Comp.}} & \textbf{28 \textit{days}}
& \egoyes & \egoyes & \egoyes & \egoyes
& \egoyes & \egoyes & \egoyes \\

\bottomrule

\end{tabular*}
\endgroup
\vspace{-5pt}

\end{table*}

%% file: section/3_ours.tex
\section{Towards Everyday Egocentric Assistants}
\label{sec:egodays}
\textbf{What does everyday life look like?}
People have different occupations, habits, and daily routines.
Even for the same person, some activities repeat regularly, while others change from day to day.
Capturing this diversity requires the flexibility to represent different lifestyles, accommodate variations in daily routines, and construct extended personal histories at scale.
Based on this philosophy, we design \sandbox{} to construct diverse everyday experiences (Sec.~\ref{ssec:sandbox}) and \ours{} to evaluate memory across those experiences (Sec.~\ref{ssec:ours}).


\subsection{\textbf{\sandbox{}}: Constructing Daily Experiences}
\label{ssec:sandbox}
\sandbox{} takes a user profile and a target number of days as input and constructs multi-day egocentric experiences in three stages: (i) generating daily schedules, (ii) composing videos based on these schedules, and (iii) generating question–answer pairs from the schedules and videos.

\subsubsection{Schedule Generation}
\label{sssec:schedule}
A user profile specifies an occupation, work pattern, meal habits, hobbies with their weekly frequency, and recurring places such as home and workplace.
Based on this profile, \sandbox{} generates daily schedules grounded in the American Time Use Survey (ATUS)~\citep{bls_atus_2025}, which records respondents' daily activities.
The waking, working, eating, and sleeping times of a respondent with a similar occupation serve as a base schedule, preserving their temporal relationships (\eg, early risers start work early).
Each activity belongs to one of four categories: \textit{work}, \textit{household}, \textit{meal}, and \textit{leisure}.
To reflect natural day-to-day variations, \emph{routine strength} controls day-to-day timing variations through Gaussian noise, while a \emph{deviation rate} controls exceptions spanning a single activity, a day, or multiple days (\eg, dinner out, day off, or a trip).
Together, these parameters allow the same profile to generate histories with different levels of regularity.
Further details are provided in the Supplementary Material.

\input{figures_tex/process}
\input{table_tex/category}

\subsubsection{Video Composition}
\label{ssec:video}
\paragraph{Video bank.}
\sandbox{} builds a video bank from diverse public egocentric datasets and YouTube recordings, organized by activity categories.
Video segments are annotated with their activity category, location, description, and temporal cues, using available metadata or a VLM when metadata is missing.
Since a person's home and workplace are unlikely to change within a month, \textit{work} and \textit{household} recordings are grouped by source so that the same source can be used across days.
In contrast, \textit{meal} and \textit{leisure} include recordings from multiple sources to reflect variations in daily experiences.

\paragraph{Clip selection.}
For each scheduled activity, we retrieve candidate clips from the video bank that match its activity type and location.
An LLM then selects a clip based on previous days to maintain continuity while avoiding unnecessary repetition.
Since combining recordings from different sources can introduce inconsistencies, we verify the selected clips along two dimensions: (i) \textbf{spatial consistency} (\eg, recurring places use a single recording within each day), and (ii) \textbf{temporal consistency} (\eg, daylight clips are placed only during daytime).
A VLM checks these constraints, and clips that violate them are reselected to resolve detected inconsistencies.

\paragraph{Video rendering.}
We combine the selected clips into a single video for each day, assigning synthetic timestamps based on the daily schedule.
Gaps without video are skipped, while each frame displays its scheduled date and time.
All clips are resized and cropped to a consistent format, and the final video is rendered at 1 fps.

\input{figures_tex/egodays}

\subsubsection{Question Taxonomy and QA Generation}
\label{ssec:qagen}

\paragraph{Question taxonomy.}
We organize questions into four categories based on temporal scope and memory requirements.

\begin{itemize}
\item \textbf{Within-day}: recalling events (\textbf{\textit{event recall}}) and their timing or order (\textbf{\textit{temporal recall}}) within a specific day.
\item \textbf{Cross-day}: answering questions over a multi-day period using evidence from one day (\textbf{\textit{single-evidence}}) or multiple days (\textbf{\textit{multi-evidence}}).
\item \textbf{Routine}: identifying recurring daily patterns.
\item \textbf{Deviation}: identifying exceptions to daily routines.
\end{itemize}

\input{figures_tex/statistics}
\paragraph{Step 1:\ Video textualization.}
We first identify what information can be extracted from the videos before converting them into structured text.
To do so, videos are divided into 20-second segments, with GPT-6.1-Terra providing free-form descriptions of sampled segments.
Based on these descriptions, we define four fields (\ie, activity, main object, food, and place), which Qwen3-VL-32B-Instruct then extracts from every segment in a fine-grained pass.
These descriptions are then consolidated into episodes of at least one minute, retaining information that persists across consecutive segments and standardizing entity names across days.
For example, ``brewing pour-over coffee'' and ``making espresso'' both become ``making coffee,'' so that recurring activities can be counted and compared.
To improve accuracy, GPT-6.1-Terra verifies the consolidated descriptions against the video frames.
Human annotators verified 97.0\% of the caption labels as correct.

\paragraph{Step 2:\ QA synthesis.}
Based on the structured episode descriptions, multiple-choice questions are generated using rule-based templates (Table~\ref{tab:templates}).
Each question specifies what to ask about (\eg, making coffee) and which period it covers (\eg, July 16). For each question, the correct answer is computed by rules (\eg, looking up an activity's start time in the episode timeline), and three distractors of the same type that are not valid answers are selected. For example, when asking what time the wearer started making coffee on July 16, the answer is start time of that activity, while the distractors are times of other activities that day.
Each question is asked at a random time after its referenced period ends.

\paragraph{Verification.}
To ensure that questions test visual memory, we filter out those that can be answered without video access.
A language model not used in generation (DeepSeek-V4-Flash) answers each question three times without access to the video, and questions answered correctly at least twice are discarded. Finally,  human annotators checked the options of all questions (97.8\% of answers and 97.3\% of distractors correct; 91.0\% of questions with all four options correct) and revised the flagged options.

\subsection{\textbf{\ours{}}}
\label{ssec:ours}
With \sandbox{}, we build \ours{}, a benchmark for testing whether memory methods can recognize daily routines and detect deviations as similar days accumulate.
It follows five profiles for 28 days each, containing 498.8 hours of video and 1,000 questions.

\input{table_tex/method_table}

\paragraph{Profiles.}
\ours{} covers five occupations: fast-food cook, truck driver, office worker, barista, and carpenter, each with distinct workplaces, working hours, and hobbies.
The videos come from public egocentric datasets, including Ego4D~\cite{grauman2022ego4d}, Ego-Exo4D~\cite{grauman2024ego}, NextMe-800~\cite{meng2026nextme}, and RekaDaily~\cite{reka2026rekadaily}, as well as long-form first-person YouTube recordings.
Each history combines recurring routines with occasional deviations.
For example, Sophie visits the gym on Tuesdays and Thursdays, takes weekends off, and goes on a three-day trip in the third week (Fig.~\ref{fig:egodays}).

\paragraph{Questions.}
The 1,000 questions span four evaluation categories: within-day (34.3\%), cross-day (32.8\%), routine (14.3\%), and deviation (18.6\%) (Fig.~\ref{fig:statistics}).
They test memory over different time scales: 30\% refer to events from the same day, while 36\% require recalling evidence more than a week old.
Each question has four answer options and is asked at a designated point in the 1 fps video stream.

%% file: figures_tex/process.tex
\begin{figure*}[t]
    \centering
    \vspace{-5pt}
    \includegraphics[width=0.9\textwidth]{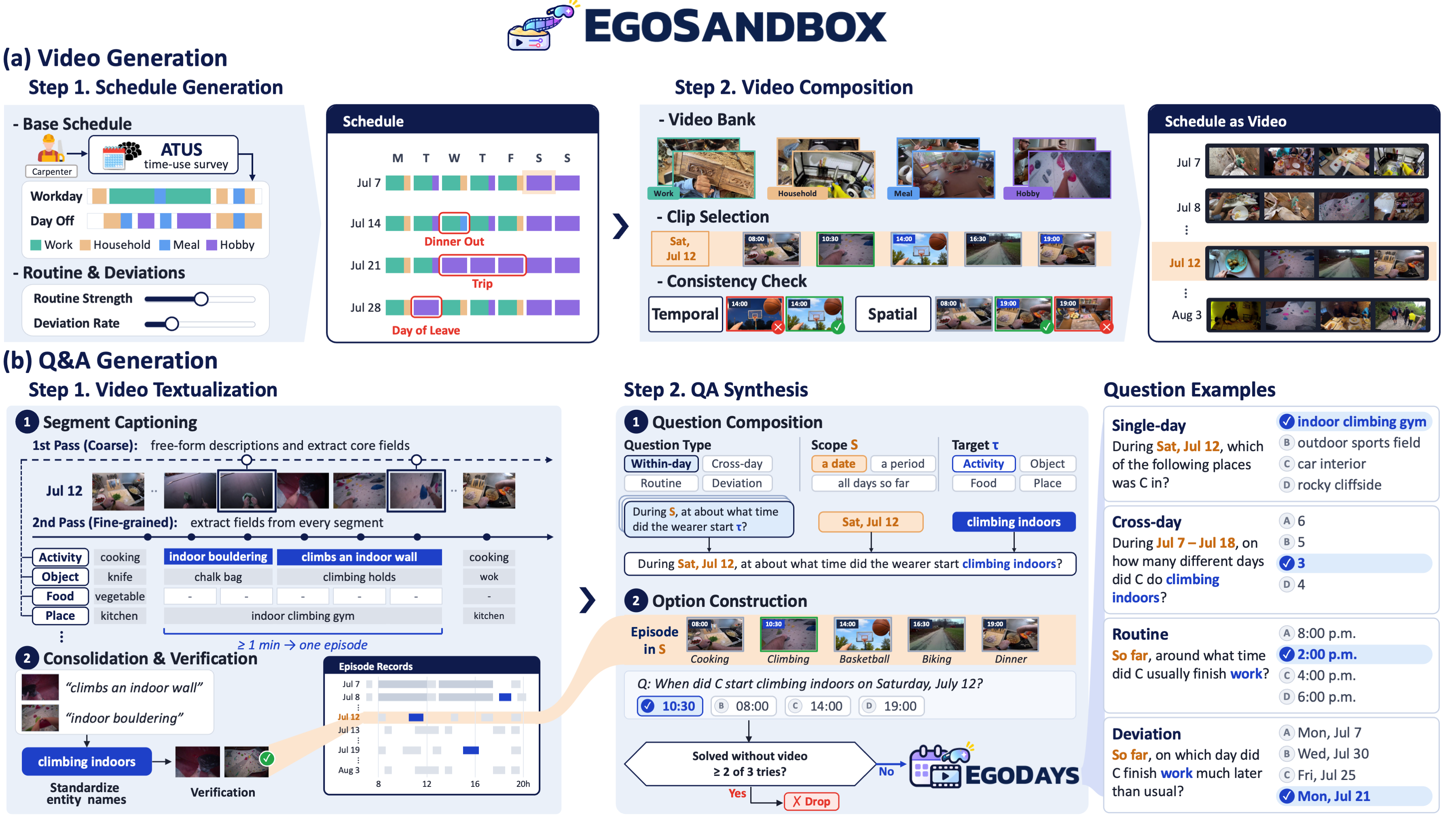}
    \vspace{-5pt}
    \caption{
    \textbf{Pipeline of \sandbox{}.} (a) \textbf{Video generation:} Daily schedules are generated from user profiles and time-use patterns, then populated with clips from existing recordings under spatial and temporal consistency constraints. (b) \textbf{QA generation:} Video content is converted into structured episode descriptions, which are used to generate and verify question--answer pairs through rule-based templates.
}
    \label{fig:process}
    \vspace{-5pt}
\end{figure*}

%% file: table_tex/category.tex
\begin{table*}[t]
\centering
\small
\caption{\textbf{Example template, answer, and distractors for each question type.} C is the camera wearer, $S$ the scope, and $\tau$ the target.}
\vspace{-7pt}
\label{tab:templates}
\resizebox{\textwidth}{!}{%
\begin{tabular}{@{}lllll@{}}
\toprule
\textbf{Category} & \textbf{Type} & \textbf{Example template} & \textbf{Answer} & \textbf{Distractors} \\
\midrule
\multirow{4}{*}{\shortstack[l]{Within-day /\\Cross-day}}
& What & During $S$, which of the following did C eat, drink or prepare? & an item that appears in $S$ & items of the same kind absent from $S$ \\
& When & During $S$, at about what time did C start $\tau$? & time of that episode & times of other episodes that day \\
& Order & During $S$, which of the following did C do first? & the activity that first appears earliest & the other three activities \\
& Count & During $S$, on how many different days did C do $\tau$? & number of days with $\tau$ & adjacent numbers \\
\midrule
\multirow{2}{*}{\shortstack[l]{Routine /\\Deviation}}
& Pattern & Around what time did C usually start $\tau$? & most common value on workdays & uncommon values \\
& Anomaly & On which day did C start $\tau$ much later than usual? & the day that departs from the rule & days that follow the rule \\
\bottomrule
\end{tabular}}
\vspace{-5pt}
\end{table*}

%% file: figures_tex/egodays.tex
\begin{figure*}[t]
    \centering
    \includegraphics[width=0.97\textwidth]{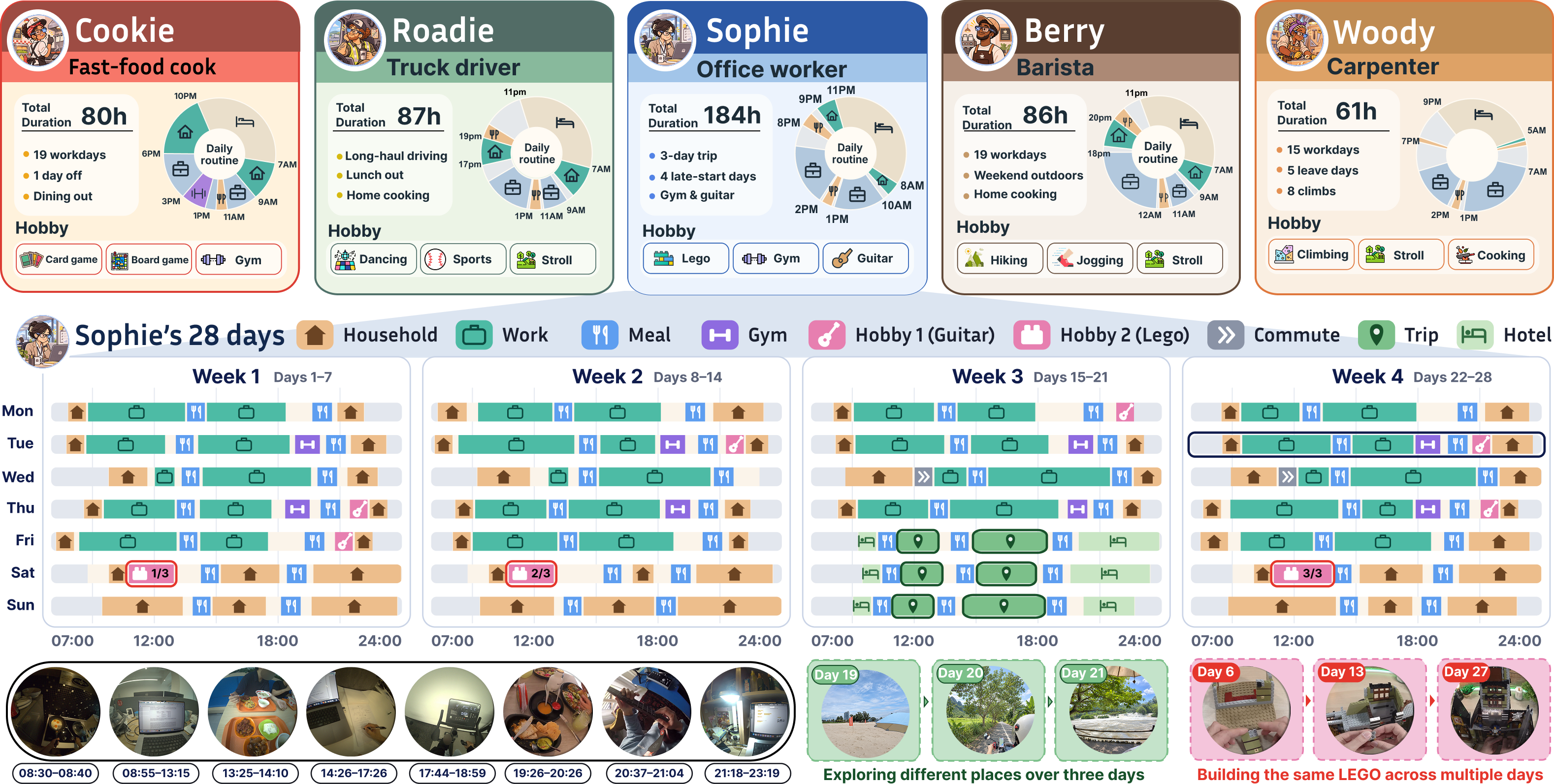}
    \caption{
    \textbf{Five profiles in \ours{} and Sophie's 28-day schedule.} The five profiles represent different occupations, daily routines, and hobbies. Sophie's schedule includes recurring gym visits on Tuesdays and Thursdays and deviations such as a three-day trip. It also includes activities that continue across weeks, such as building the same LEGO set over three weeks, resuming where she left off.
    }
    \label{fig:egodays}
\end{figure*}

%% file: figures_tex/statistics.tex
\begin{figure}[t]
    \centering
    \includegraphics[width=\linewidth]{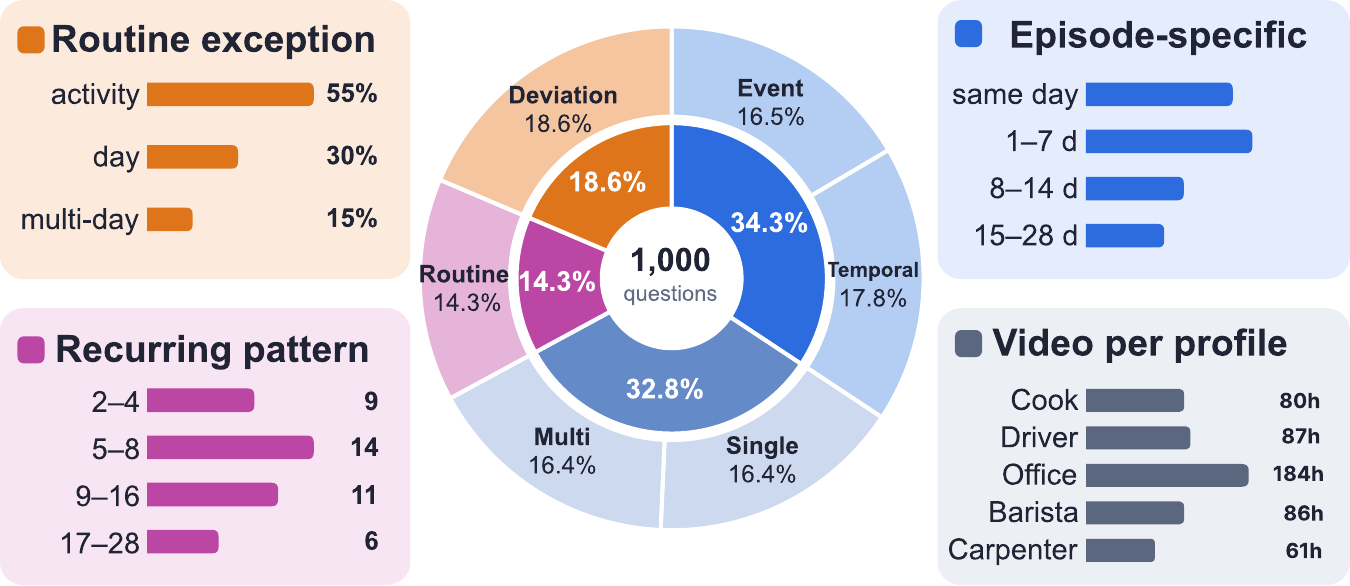}
    \caption{\textbf{Statistics of \ours{}.} The inner ring shows four question categories and the outer ring shows six question types.}
\label{fig:statistics}
\vspace{-8pt}
\end{figure}

%% file: table_tex/method_table.tex
\definecolor{gainc}{RGB}{47,107,217}
\definecolor{belowc}{RGB}{217,115,30}

\begin{table*}[t]
\centering
\caption{
\textbf{Main results on \ours{}.}
Multiple-choice accuracy (\%) on the 1,000 questions, averaged over four runs with rotated options; chance is 25\%.
Cell shading shows the gain over \emph{No video}, scaled within each column (darkest: largest gain in that column); orange marks no gain.
$^{*}$StreamForest feeds its entire memory to the answering model as visual tokens, so its budget is bounded by the 32K-token context of its Qwen2-7B backbone; we therefore use 64\,MiB ($\approx$28K tokens) instead of 2\,GiB.
}
\label{tab:main}
\begingroup
\small
\setlength{\tabcolsep}{3pt}
\renewcommand{\arraystretch}{1.1}
\begin{tabular*}{\textwidth}{@{\extracolsep{\fill}} c l l l c c cc cc c c | c @{}}
\toprule
& \multirow{2}{*}{\textbf{Method}} & \multirow{2}{*}{\shortstack[l]{\textbf{Visual}\\\textbf{input}}} & \multirow{2}{*}{\textbf{Memory}} & \multirow{2}{*}{\textbf{Budget}} & \multirow{2}{*}{\textbf{Trained}}
& \multicolumn{2}{c}{\textbf{Within-day}} & \multicolumn{2}{c}{\textbf{Cross-day}} & \multirow{2}{*}{\textbf{Routine}} & \multirow{2}{*}{\textbf{Deviation}} & \multirow{2}{*}{\textbf{Overall}} \\
\cmidrule(lr){7-8}\cmidrule(lr){9-10}
& & & & & & Event & Temporal & Single & Multi & & & \\
\midrule
\multirow{2}{*}{\rotatebox{90}{\textit{Ref.}}} & GT evidence & Oracle & None & -- & $\times$ & 86.8 & 95.9 & 76.7 & 61.6 & 80.1 & 65.2 & 77.7 \\
 & No video & -- & None & -- & $\times$ & 20.0 & 20.4 & 15.4 & 17.8 & 32.0 & 20.2 & 20.7 \\
\midrule
\multirow{3}{*}{\rotatebox{90}{\textit{Offline}}} & Uniform & 64 fr. & None & -- & $\times$ & \cellcolor{gainc!47}42.4 & \cellcolor{gainc!25}38.6 & \cellcolor{gainc!42}35.5 & \cellcolor{gainc!42}39.6 & \cellcolor{gainc!31}40.4 & \cellcolor{gainc!36}27.8 & \cellcolor{gainc!40}37.1 \\
 & AKS & 64 fr. & Frame features & -- & $\times$ & \cellcolor{gainc!55}46.2 & \cellcolor{gainc!55}60.7 & \cellcolor{gainc!31}30.2 & \cellcolor{gainc!55}46.6 & \cellcolor{gainc!48}45.1 & \cellcolor{gainc!55}31.7 & \cellcolor{gainc!55}43.4 \\
 & VideoTree & $\leq$64 fr. & Caption tree & -- & $\times$ & \cellcolor{gainc!46}41.7 & \cellcolor{gainc!18}33.7 & \cellcolor{gainc!55}41.8 & \cellcolor{gainc!43}40.4 & \cellcolor{gainc!36}41.8 & \cellcolor{gainc!34}27.3 & \cellcolor{gainc!40}37.4 \\
\midrule
\multirow{7}{*}{\rotatebox{90}{\textit{Online}}} & EgoRAG & 1\,fps & Caption index & Unbounded & $\times$ & \cellcolor{gainc!25}31.8 & \cellcolor{belowc!30}18.0 & \cellcolor{gainc!30}29.7 & \cellcolor{gainc!5}18.8 & \cellcolor{belowc!30}30.8 & \cellcolor{gainc!6}21.5 & \cellcolor{gainc!10}24.8 \\
\cmidrule(l){2-13}
 & SimpleStream & 1\,fps & Frames & 4 fr. & $\times$ & \cellcolor{gainc!27}32.7 & \cellcolor{gainc!5}23.0 & \cellcolor{gainc!42}35.8 & \cellcolor{gainc!21}29.0 & \cellcolor{belowc!30}29.9 & \cellcolor{gainc!28}26.1 & \cellcolor{gainc!21}29.2 \\
 & FIFO & 1\,fps & Frames & 64 fr. & $\times$ & \cellcolor{gainc!27}33.0 & \cellcolor{gainc!7}25.8 & \cellcolor{gainc!33}31.1 & \cellcolor{gainc!27}31.7 & \cellcolor{belowc!30}30.4 & \cellcolor{gainc!38}28.2 & \cellcolor{gainc!22}29.9 \\
 & Reservoir & 1\,fps & Frames & 64 fr. & $\times$ & \cellcolor{gainc!51}44.5 & \cellcolor{gainc!15}31.5 & \cellcolor{gainc!39}34.3 & \cellcolor{gainc!50}43.9 & \cellcolor{gainc!15}36.0 & \cellcolor{gainc!44}29.4 & \cellcolor{gainc!38}36.4 \\
 & FluxMem & 1\,fps & Visual tokens & 2\,GiB & $\times$ & \cellcolor{gainc!39}38.8 & \cellcolor{gainc!14}30.3 & \cellcolor{gainc!42}35.4 & \cellcolor{gainc!31}34.1 & \cellcolor{gainc!8}34.3 & \cellcolor{gainc!19}24.2 & \cellcolor{gainc!29}32.6 \\
\cmidrule(l){2-13}
 & StreamForest-7B & 1\,fps & Event tree & 64\,MiB$^{*}$ & $\checkmark$ & \cellcolor{gainc!43}40.6 & \cellcolor{gainc!5}24.2 & \cellcolor{gainc!20}25.0 & \cellcolor{gainc!50}43.9 & \cellcolor{gainc!55}46.9 & \cellcolor{gainc!5}20.4 & \cellcolor{gainc!29}32.8 \\
 & StreamTTT-4B & 1\,fps & KV + fast wts. & 2\,GiB & $\checkmark$ & \cellcolor{gainc!25}32.1 & \cellcolor{gainc!5}24.2 & \cellcolor{gainc!7}18.9 & \cellcolor{gainc!42}39.6 & \cellcolor{belowc!30}30.1 & \cellcolor{gainc!19}24.2 & \cellcolor{gainc!18}28.0 \\
\bottomrule
\end{tabular*}
\endgroup
\end{table*}

%% file: section/4_results.tex
\section{Experiments}
\label{sec:experiments}

\subsection{Setup}
\label{ssec:setup}

\paragraph{Evaluation protocol.}
As described in Sec.~\ref{ssec:ours}, each method reads a 28-day history as a 1 fps stream and answers questions posed at predefined timestamps using only the video observed up to each question's timestamp.
For a controlled comparison, all methods without their own trained models answer with Qwen2.5-VL-7B~\cite{bai2025qwen25vltechnicalreport}, which receives each question.
Methods that pass frames to the model are given at most 64 frames of $512{\times}512$ pixels in temporal order (about 21k tokens), unless their original design fixes a smaller number.
Methods that keep other representations, and trained memory methods, follow their own memory budgets.
We report multiple-choice accuracy; since it depends on the position of the correct option~\cite{liu2024mmbench}, each question is asked four times with the options rotated, and we average over the four runs (chance: 25\%).

\paragraph{Baselines.}
We compare offline methods (Uniform, AKS~\cite{tang2025adaptive}, VideoTree~\cite{wang2025videotree}), which select frames after receiving a question, with online methods that maintain memory without knowing future questions.
Among online methods, EgoRAG~\cite{yang2025egolife} maintains a growing caption-based memory, while fixed-budget methods update memory by retaining recent frames (SimpleStream~\cite{shen2026simple}, FIFO), uniformly sampling past frames (Reservoir~\cite{vitter1985random}), or compressing visual tokens (FluxMem~\cite{xie2026fluxmem}).
StreamForest~\cite{zeng2026streamforest} and StreamTTT~\cite{chen2026streamttt} instead use trained memory models.
We also include two reference points: \emph{No video}, which answers without visual input, and \emph{GT evidence}, which provides annotated evidence frames.
Implementation details are provided in the supplementary material.

\input{table_tex/backbone_table}
\input{figures_tex/failure_figure}

\subsection{Main Results}
\label{ssec:main_results}
Table~\ref{tab:main} presents the accuracy of all methods on \ours{} by category.
Even offline methods, which select frames after seeing the question, reach at most 43.4\%, far below GT evidence (77.7\%). This holds across VLM backbones (Table~\ref{tab:backbone}): with the same frames, AKS remains the best and FIFO the worst on every backbone, and the gap to GT evidence persists even with stronger backbones.


\paragraph{Finding 1. Knowing the question is not what is missing.}
Offline methods choose their frames after seeing the question, yet this helps only when the question names the day and asks about a moment within it: on \textit{Temporal}, the best offline method leads the best online one by 29 points (60.7\% vs.\ 31.5\%).
In every other category the two are within 6 points, and on \textit{Routine} the best online method is ahead.
Online memory therefore does not fail mainly because it must store before the question arrives.
These results suggest that even with the question and the full history available, selecting the right day among many similar ones remains challenging.

\paragraph{Finding 2. Summarized memory retains routines but loses deviations.}
On \textit{Routine}, the strongest method is StreamForest (46.9\%), whose memory merges event nodes with similar content~\cite{zeng2026streamforest}; in a history of similar days, these are the repeated occurrences of a routine.
On \textit{Deviation}, the same method is the weakest (20.4\%), at the level of answering without video (20.2\%).
The other methods that keep a summarized form of the stream (\ie, captions in EgoRAG, compressed tokens in FluxMem, and updated weights in StreamTTT) also stay within four points of that level.
These results suggest that memory representations emphasizing recurring patterns may struggle to preserve the details that distinguish exceptional days.

%% file: table_tex/backbone_table.tex
\begin{table}[t]
\centering
\small
\setlength{\tabcolsep}{4pt}
\caption{\textbf{VLM backbones.} Overall accuracy (\%) under the same setting.}
\label{tab:backbone}
\resizebox{\columnwidth}{!}{%
\begin{tabular}{lcccc}
\toprule
\multirow{2}{*}{Method} & LLaVA-OV & Qwen2.5-VL & InternVL3.5 & Qwen2.5-VL \\
 & 7B & 7B & 8B & 32B \\
\midrule
GT evidence & 58.0 & 77.7 & 76.8 & 82.0 \\
\midrule
Uniform & 30.4 & 37.1 & 39.5 & 42.8 \\
AKS & \textbf{32.5} & \textbf{43.4} & \textbf{46.2} & \textbf{49.7} \\
VideoTree & 30.9 & 37.4 & 40.7 & 42.0 \\
\midrule
FIFO & 26.0 & 29.9 & 28.0 & 26.4 \\
Reservoir & 31.2 & 36.4 & 39.9 & 43.5 \\
\bottomrule
\end{tabular}}
\vspace{-12pt}
\end{table}

%% file: figures_tex/failure_figure.tex
\begin{figure*}[t]
\centering
\includegraphics[width=\linewidth]{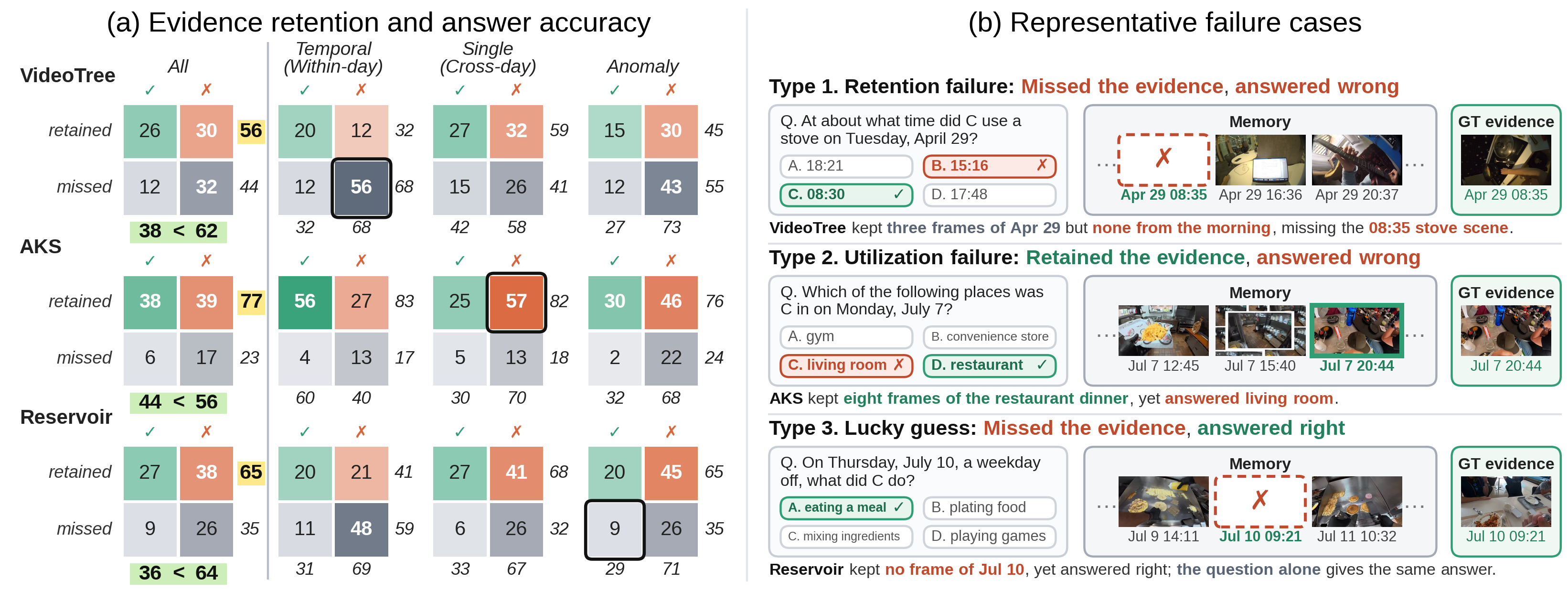}
\caption{\textbf{Evidence retention vs.\ utilization.} (a) Share of questions (\%) by whether the memory holds a frame inside the evidence (retained) or not (missed) and whether the answer is correct, with row and column sums; \textcolor[HTML]{2F9E74}{\checkmark} and \textcolor[HTML]{D9653B}{\ding{55}} denote correct and wrong answers. Outlined cells are the cases in (b): VideoTree finds the day but not the moment; AKS retains the evidence yet misses it among other frames; Reservoir answers correctly from the question alone without any frame of that day.}
\label{fig:failure}
\end{figure*}

%% file: section/5_analysis.tex
\section{Why Do Memory Methods Fail?}
\label{sec:analysis}
In this section, we aim to identify where memory methods fail on \ours{} and why.
We first ask whether the evidence is lost or kept but not used (Sec.~\ref{sec:retention}), and then examine what keeps the model from using it (Sec.~\ref{sec:memory}).
Since offline methods fail in much the same way as online ones (Finding~1), we analyze methods that pass frames to the base model, whose memory contents can be inspected directly.

\subsection{Evidence Is Retained but Not Utilized}
\label{sec:retention}
As shown in Table~\ref{tab:main}, providing the ground-truth evidence raises accuracy to 77.7\%.
Is the gap due to losing the evidence, or to failing to use it?
We classify each question along two axes:
(1)~\emph{\textbf{Retention}}, whether a memory frame lies inside the evidence, and
(2)~\emph{\textbf{Correctness}}, whether the answer is right.
Fig.~\ref{fig:failure}a shows that methods differ in how much they retain, from 56\% of questions for VideoTree to 77\% for AKS.
Yet even when the evidence is retained, they answer only 42--50\% of those questions correctly, against 77.7\% with the evidence frames alone.
\textbf{Keeping the evidence is not enough; the model often fails to use it among the other frames in memory.}
Fig.~\ref{fig:failure}b shows one example of each case: retention failure, utilization failure, and a lucky guess made without the evidence.

\subsection{Why Is the Evidence Not Utilized?}
\label{sec:memory}
Why does the model fail to use evidence that is already in memory?
To examine this, we look at how the other days in memory affect the answer and what the memory holds of each day.

\input{figures_tex/days_diary_figure}

\paragraph{Similar days hide the evidence.}
\label{sec:stages}
To isolate the effect of the other days, we narrow the range of uniform sampling to
(1)~\emph{\textbf{Date range}}, the period stated in the question (\eg, ``this week'', ``so far''), and
(2)~\emph{\textbf{Evidence days}}, the exact days that hold the evidence.

Fig.~\ref{fig:days} shows that Date range helps only within-day questions, where the stated period is the evidence day itself.
However, for other types of questions, which require finding the right days within a longer period, it barely helps, whereas Evidence days close more than half of the gap to GT evidence.
Even when the question states a period, the evidence lies on only a few days within it, so most frames sampled from that period come from days that do not hold the evidence.
Choosing frames by content does not help either: AKS beats Uniform by 22 points when the question names the day (\textit{Temporal}) but not when the day has to be found (\textit{Single}).
\textbf{The hard part is identifying which of many similar days the question is about}, especially for \textit{Deviation}, where the unusual day barely differs from the rest.

\paragraph{What a day leaves in memory.}
Does the memory keep each day apart from the others?
To test this, we examine what memory methods recall about individual days.
At the end of each week, each method describes what the camera wearer did on each earlier day from its 64 memory frames, and a judge (Claude Sonnet~5.5) compares each description with that day's annotated activities.\footnote{Here we use Qwen2.5-VL-32B instead of 7B for stable text generation; the 7B model often stops after one sentence or repeats the same action.}

We measure (1)~\emph{\textbf{Recall}}, the share of the day's activities a description mentions, and (2)~\emph{\textbf{Precision}}, the share of mentioned activities that happened on that day (Fig.~\ref{fig:diary}).
As days accumulate, recall falls for every method, and doubling the memory to 128 frames raises it but does not stop the fall.
Precision also falls, from about 70\% to 55\%, and is no higher with 128 frames: descriptions increasingly include activities from other days, routine ones more often than rare ones (15.0\% vs.\ 8.0\% for Uniform).
\textbf{A day's details are lost, and usual activities take their place.}

%% file: figures_tex/days_diary_figure.tex
\begin{figure*}[t]
\centering
\begin{minipage}[t]{0.485\linewidth}
\centering
\includegraphics[width=\linewidth]{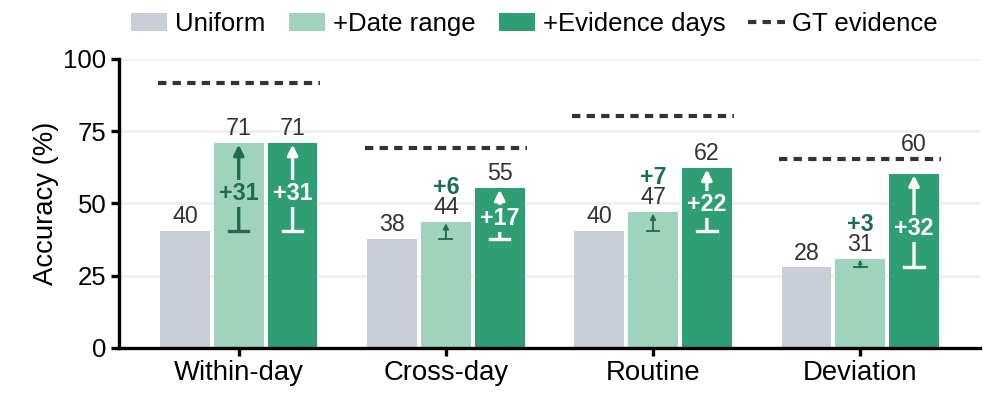}
\caption{\textbf{Similar days hide the evidence.} Accuracy (\%) of uniform sampling over the whole history (Uniform), the Date range, and the Evidence days. Arrows mark the gain over Uniform.}
\label{fig:days}
\end{minipage}\hfill
\begin{minipage}[t]{0.485\linewidth}
\centering
\includegraphics[width=\linewidth]{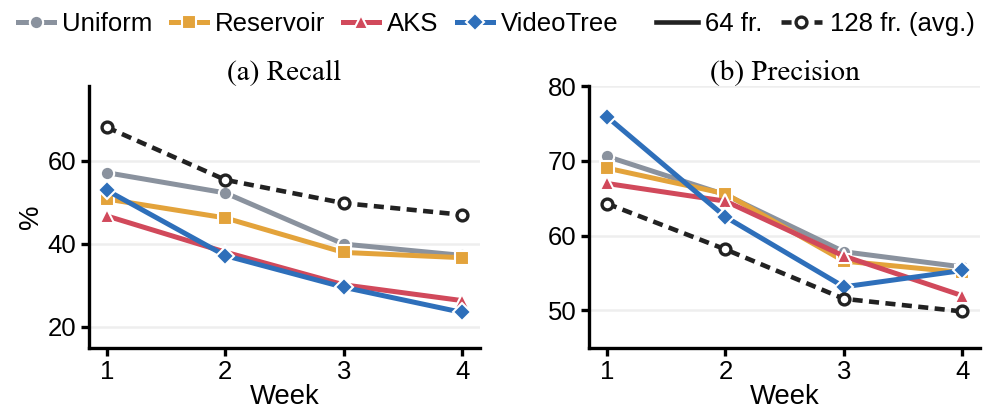}
\caption{\textbf{What a day leaves in memory.} Recall and precision of descriptions of earlier days at the end of each week. The dotted line is the 128-frame memory averaged over Uniform, Reservoir, and AKS.}
\label{fig:diary}
\end{minipage}
\vspace{-8pt}
\end{figure*}

%% file: section/6_conclusion.tex
\section{Discussion}
\label{sec:discussion}
Long-term video memory research has largely focused on what to preserve under limited storage, and a common strategy is to compress or merge similar observations~\cite{zeng2026streamforest,xie2026fluxmem}.
This strategy often rests on the assumption that similar observations are redundant.
Everyday experience breaks this assumption: people repeat similar activities across days, and the subtle differences between those days are often exactly what a user later asks about.
Our results are consistent with this mismatch: as days accumulate, methods keep the routine that repeats but lose the details that set one day apart from another.
Better preservation alone would not close the gap, however.
Methods must also find the right day among many similar ones and use the evidence they retrieve, and they currently fall short on both.
We therefore suggest that memory for everyday assistants should treat similar days as experiences to tell apart rather than as redundancy to remove, both when deciding what to store and when retrieving evidence.

\section{Conclusion}
\label{sec:conclusion}
In this work, we ask whether memory methods can recognize daily routines and detect deviations as everyday experiences accumulate.
To study this, we present \sandbox{}, a configurable environment for constructing multi-day egocentric experiences from existing videos, and \ours{}, a benchmark built on it.
Our results show that current methods keep what usually happens but lose what made a particular day different: they struggle to localize evidence among similar days, and often fail to use it even when it is retained.
We hope \sandbox{} and \ours{} serve as a foundation for everyday AI assistants that remember what typically happens while distinguishing what happened differently on a particular day.

%% file: section/7_llm_usage.tex
\newpage
\section*{LLM Usage Statement}
LLM-based assistants (Claude and GPT models) were used to help with coding and with editing the text and figures.
As described in Sec.~\ref{ssec:sandbox}, LLMs and vision--language models are also components of the proposed data-generation pipeline.
The authors reviewed all outputs and take full responsibility for the content of this paper.

%% file: section/suppl/a_limitation.tex
\clearpage
\setcounter{page}{1}
\maketitlesupplementary
\appendix
\section{Limitations}
\label{sec:sup_limitations}

\paragraph{Composed histories.}
The histories of \ours{} are composed from existing recordings, not recorded by one wearer over 28 days.
Except for the office worker, whose history comes mostly from a single NextMe-800 wearer, the clips of a history come from different recordings, so the wearer's hands, companions, and the places of meals and leisure can change between clips (Sec.~\ref{sec:sup_video}).
\ours{} therefore tests memory of what the wearer did and when, but not memory that relies on the same people or objects persisting across days (\eg, where an item was last left).

\paragraph{Coverage of everyday life.}
Each day contains 2.2 to 6.6 hours of video, and the time without video is skipped, so a history does not cover the whole day.
Although this is less than what a wearable assistant could observe, full-day coverage is not expected in practice either: private moments (\eg, in the bathroom) are not recorded, and the battery of current smart glasses does not last a full day of continuous recording.
The schedules follow the time-use patterns of full-time workers in the United States, and deviations are limited to a late start of work, changed meal place, a skipped or replaced hobby, a day off, and a trip.
\ours{} also fixes one configuration per profile, so the effect of the routine strength or the deviation rate alone is not separated from that of the profile; \sandbox{} can generate such controlled comparisons, which we leave for future work.

\paragraph{Question coverage.}
Questions are multiple-choice and generated from templates over four fields (activity, main object, food, and place), so they do not cover speech, which the videos do not contain, or information outside these fields.
The labels behind the questions are produced by models; although we verify them automatically and with human annotators (Sec.~\ref{sec:sup_quality}), some errors may remain.

%% file: section/suppl/b_benchmark.tex
\section{Additional Benchmark Details}
\subsection{Schedule Configuration}
\label{sec:sup_schedule}
We describe how \sandbox{} turns a user profile into daily schedules (Sec.~\ref{sssec:schedule} of the main paper) and the configuration used for \ours{}.

\paragraph{Base schedule from ATUS.}
We use the 2025 American Time Use Survey~\cite{bls_atus_2025}, which records one 24-hour diary per respondent.
We keep full-time employed respondents and exclude diaries recorded on holidays, which leaves 2{,}597 diaries.
Because a diary covers a single day, each profile takes two respondents: one whose diary is a weekday on which they worked, and one whose diary is a weekend day on which they did not.
Both are sampled with the survey weights from respondents in the profile's occupation group.
From each diary we take the times of waking, going to bed, starting and ending work, the three meals, and exercise (Table~\ref{tab:supp_atus}); a time missing from the diary is sampled from the other candidates.
Taking all times from one respondent keeps the relationships among them (\eg, early risers start work early), which would be lost if each were sampled independently.
A respondent whose times cannot form a valid day is resampled up to five times.

\begin{table}[h]
\centering
\small
\caption{\textbf{ATUS diary entries used for the base schedule.} Codes are ATUS activity codes.}
\label{tab:supp_atus}
\begin{tabular}{ll}
\toprule
Schedule time & ATUS diary entry \\
\midrule
Wake-up, bedtime     & Sleeping (0101): end of the first and \\
                     & start of the last sleep episode \\
Work start, work end & Working (0501) at the workplace \\
Breakfast            & Eating and drinking (1101) starting \\
                     & in 05:00--10:30 \\
Lunch                & Same, 10:30--15:00 \\
Dinner               & Same, 16:00--22:00 \\
Exercise             & Sports and exercise (1301) \\
Commute              & Travel (18) right before and after work \\
\bottomrule
\end{tabular}
\end{table}

\paragraph{From times to a day.}
Each day follows one of four templates: a workday, a day off with a hobby, a day off at home, and a trip day.
A template is an ordered list of activity slots; for example, a workday consists of a morning at home, work, lunch, work, dinner, an optional hobby, and an evening at home.
The ATUS times fix where the slots start, meals have fixed lengths (\eg, 45 minutes for lunch), and the remaining slots fill the time in between.
Hobbies are assigned to days of the week according to their weekly frequency, and each profile specifies where each meal is usually eaten.
Travel between home and work takes a gap sampled from the commute times in ATUS (median 20 min).

\begin{table*}[t]
\centering
\small
\setlength{\tabcolsep}{4pt}
\caption{\textbf{Schedule configuration and resulting deviations for \ours{}.} Profiles are ordered by deviation rate. The lower block counts days in the schedules, whereas Fig.~\ref{fig:statistics} of the main paper reports shares of deviation questions, so the two do not correspond. $^\dagger$The three consecutive days of one trip.}
\label{tab:supp_config}
\begin{tabular}{lccccc}
\toprule
 & Berry (Barista) & Rodie (Truck driver) & Cookie (Cook) & Sophie (Office worker) & Woody (Carpenter) \\
\midrule
\rowcolor{black!6}\multicolumn{6}{l}{\textbf{\textit{Configuration}}} \\
ATUS occupation group          & Service & Transportation & Service & Professional & Construction \\
Routine strength $s$           & 0.7 & 0.7 & 0.7 & 0.7 & 0 \\
Deviation rate                 & 0.05 & 0.10 & 0.15 & 0.35 & 0.55\\
\midrule
\rowcolor{black!6}\multicolumn{6}{l}{\textbf{\textit{Resulting 28 days}}} \\
Workdays                       & 19 & 19 & 19 & 19 & 15 \\
Weekend days off               & 8 & 8 & 8 & 6 & 8 \\
Days with activity deviation & 0 & 1 & 3 & 9 & 10 \\
Days with day deviation      & 1 & 1 & 1 & 3$^\dagger$ & 5 \\
\bottomrule
\end{tabular}
\end{table*}

\paragraph{Routine strength.}
Since real people do not wake up or eat at exactly the same time every day, we add noise to the base schedule on each day.
Every ATUS time is shifted independently by Gaussian noise $\epsilon \sim \mathcal{N}(0, \sigma^2)$.
The routine strength $s \in [0, 1]$ sets $\sigma = 45 - 25s$ minutes, so that a stronger routine means a smaller $\sigma$ ($\sigma = 27.5$ minutes at $s = 0.7$).
A shifted time that no longer forms a valid day is redrawn up to five times and clipped afterwards.
The noise shifts times only: which hobby takes place on which day of the week and where each meal is eaten follow a weekly pattern that is fixed per profile.

\paragraph{Deviations.}
A deviation is a departure from this weekly pattern.
On each day, a deviation occurs with the deviation rate and is then chosen at random to be one of two kinds.
(i) \textit{Activity}: one activity differs from the usual. A meal is eaten at a different place (\eg, a dinner out), work starts later than usual, a hobby or exercise session is skipped, or a different hobby takes its place.
(ii) \textit{Day}: the whole day differs from the usual. A workday becomes a day off.
If the chosen kind is not possible on that day (\eg, a weekend day cannot become a day off), the other kind is used.
A day deviation can also span several days: a trip replaces consecutive whole days, weekend days included, and its length is given in the profile.
A day takes at most one deviation.

\paragraph{Configuration for \ours{}.}
Table~\ref{tab:supp_config} lists the settings used to generate the five 28-day histories and the deviations they contain.
We vary the deviation rate across profiles so that the histories range from almost fully regular (one deviating day for the barista) to irregular (more than half of the days for the carpenter).
The carpenter is the irregular end on both settings, with the highest deviation rate and the weakest routine ($s = 0$).

\subsection{Video Sources and Composition}
\label{sec:sup_video}
Ego4D clips are formed from the narrations and five-minute summaries of the dataset, while YouTube recordings, which have no annotation, are captioned by a VLM every 30 seconds from 15 frames.
For each slot, up to ten candidates are retrieved from the bank.
A clip is never used twice within a history, and a clip does not have to fill its slot, so part of a slot may have no video.
The daily videos are rendered at $1024 \times 1024$ and 1\,fps without audio.

\paragraph{Composition of \ours{}.}
Table~\ref{tab:supp_video} lists the sources and the amount of video per profile.
In total, \ours{} contains 1{,}817 clips cut from 687 distinct source recordings; some Ego4D recordings are shared across profiles.
For the barista, the truck driver, and the cook, work and home come from one YouTube channel each, and meals and leisure come from Ego4D, so the hands, companions, and places of meals and leisure change from day to day.
The office worker is built from the recordings of a single NextMe-800 wearer: each day of the schedule is assigned one recorded day, and its footage is placed into the scheduled slots in the recorded order, so home, workplace, and most meals are the wearer's own.
Since NextMe-800 is recorded with a fisheye camera, clips from other sources are warped and masked to the same circular view.
The carpenter's work comes from RekaDaily woodworking recordings, and the other activities mostly from Ego4D.
All source recordings are used in accordance with their licenses and terms of use, and we do not redistribute the source videos.

\begin{table*}[t]
\centering
\small
\setlength{\tabcolsep}{4pt}
\caption{\textbf{Video sources and amount of video per profile in \ours{}.} Hours are the length of the scheduled time covered by video. $^\dagger$Includes 0.5 hours of commuting.}
\label{tab:supp_video}
\begin{tabular}{lccccc}
\toprule
 & Berry (Barista) & Rodie (Truck driver) & Cookie (Cook) & Sophie (Office worker) & Woody (Carpenter) \\
\midrule
\rowcolor{black!6}\multicolumn{6}{l}{\textbf{\textit{Source}}} \\
Work     & YouTube & YouTube & YouTube & NextMe-800 & RekaDaily \\
Household     & YouTube & YouTube & YouTube & NextMe-800 & YouTube \\
Meal     & Ego4D & Ego4D & Ego4D & NextMe-800, Ego4D & Ego4D \\
Leisure  & Ego4D & Ego4D & Ego4D & NextMe-800, YouTube, Ego4D & Ego4D, Ego-Exo4D \\
\midrule
\rowcolor{black!6}\multicolumn{6}{l}{\textbf{\textit{Hours of video}}} \\
Work     & 40.2 & 48.0 & 46.7 & 117.0 & 8.1 \\
Household     & 11.4 & 9.4 & 8.5 & 20.2 & 7.4 \\
Meal     & 3.6 & 11.7 & 12.2 & 27.9 & 21.0 \\
Leisure  & 30.8 & 17.9 & 12.6 & 18.9 & 24.8 \\
Total    & 86.0 & 87.0 & 79.9 & 184.6$^\dagger$ & 61.3 \\
\midrule
Clips              & 268 & 200 & 163 & 1{,}033 & 153 \\
Source recordings  & 130 & 130 & 104 & 225 & 153 \\
Hours per day      & 3.1 & 3.1 & 2.9 & 6.6 & 2.2 \\
\bottomrule
\end{tabular}
\end{table*}

\subsection{Video Textualization}
\label{sec:sup_textualization}
Each 28-day video is converted into structured episode descriptions, from which questions are generated with rule-based templates (Sec.~\ref{ssec:qagen}).
An \emph{episode} is one clip placed in the schedule, at least one minute long.
Textualization has two stages: \textbf{\textit{(1) segment captioning}} textualizes every 20-second segment, and \textbf{\textit{(2) episode consolidation}} combines the captions of each episode into one description and standardizes their labels.

\paragraph{Stage 1: Segment captioning.}
This stage converts every video segment into structured text with a fixed set of fields, so that segments can be counted and compared across days.
Fixing these fields without inspecting the videos, however, can miss information they contain or ask about information they lack.
We therefore first determine the fields from a sample of the videos (\textbf{\textit{schema pass}}) and then extract them from every segment (\textbf{\textit{extraction pass}}).
Each day's video is split into 20-second segments within episode boundaries.
Table~\ref{tab:supp_textualization} lists the number of episodes and segments per profile.\\
\textbf{\textit{(1) Schema pass.}} This pass decides which fields to extract.
We first sample segments uniformly over each day.
Since uniform sampling can miss scenes that rarely appear in the video, we also cluster all segments by visual similarity and add a segment from each cluster not covered by the uniform sample.
For each of these sampled segments, a VLM (GPT-6.1-Terra) freely describes what it sees, and from these descriptions we derive the kinds of information the videos contain (18--19 per profile; \eg, the wearer's activity, held objects, food, place, people, on-screen text).
We keep four of them as answer fields: \emph{activity}, \emph{main object}, \emph{food}, and \emph{place}.\\
\textbf{\textit{(2) Extraction pass.}} With the fields fixed, a VLM (Qwen3-VL-32B-Instruct) extracts them from every segment.
It receives all 20 frames of a segment (1\,fps), together with the field definitions from the schema pass, and returns the fields in a fixed structured format.
The prompt asks it to describe only what is visible, without guessing the wearer's purpose or anything outside the frames.

\paragraph{Stage 2: Episode consolidation.}
This stage turns the segment captions into one description per episode, with consistent labels across the 28 days.\\
\textbf{\textit{(1) Summarization.}} Questions ask what the wearer does over an episode, not in a single moment, and the caption of a single segment may be imprecise.
An LLM (GPT-6.1-Terra) therefore summarizes each episode from all of its segment captions, keeping only what persists for about a minute or longer (three consecutive 20-second segments).\\
\textbf{\textit{(2) Label linking.}} Captions often refer to the same activity, object, food, or place with different expressions (\eg, \emph{brewing pour-over coffee} and \emph{making espresso drinks}).
The same LLM therefore unifies such expressions under a single label (\emph{making coffee}).
Table~\ref{tab:supp_textualization} gives the resulting number of labels per field, and Sec.~\ref{sec:sup_quality} describes how the labels are checked against the frames.

\begin{table}[h]
\centering
\small
\caption{\textbf{Textualization per profile.} \textbf{\textit{Episodes}}: clips placed in the schedule. \textbf{\textit{Segments}}: 20-second units. \textbf{\textit{Labels}}: activity / object / food / place.}
\label{tab:supp_textualization}
\resizebox{\columnwidth}{!}{%
\begin{tabular}{@{}lrrrc@{}}
\toprule
\textbf{Profile} & \textbf{Hours} & \textbf{Episodes} & \textbf{Segments} & \textbf{Labels} \\
\midrule
Barista       & 86.0  & 268   & 15{,}554 & 32 / 130 / 111 / 35 \\
Truck driver  & 87.0  & 200   & 15{,}703 & 21 / 99 / 99 / 34 \\
Cook          & 79.9  & 163   & 14{,}435 & 25 / 84 / 100 / 10 \\
Office worker & 184.6 & 1{,}033 & 33{,}502 & 40 / 213 / 95 / 189 \\
Carpenter     & 61.3  & 153   & 11{,}052 & 37 / 134 / 96 / 25 \\
\midrule
Total         & 498.8 & 1{,}817 & 90{,}246 & \\
\bottomrule
\end{tabular}}
\end{table}

\subsection{Question Templates}
\label{sec:sup_qa}
Questions are generated from the structured episode descriptions (Sec.~\ref{sec:sup_textualization}) with rule-based templates, not written by a model.
\begin{table*}[t]
\centering
\footnotesize
\caption{\textbf{Examples of answer rules $R_T$.} $R_T$ is defined by the set expressions; the SQL-like queries are for illustration only and are not part of our implementation. $a$: answer, $v_1$--$v_3$: distractors.}
\label{tab:supp_rules}
\renewcommand{\arraystretch}{1.25}
\begin{tabularx}{\textwidth}{@{}>{\raggedright\arraybackslash}p{3.4cm}>{\raggedright\arraybackslash}p{4.3cm}>{\raggedright\arraybackslash}p{4.4cm}l>{\raggedright\arraybackslash}X@{}}
\toprule
\textbf{Template $T$} & \textbf{$R_T(E_S, \tau)$} & \textbf{SQL-like query} & \textbf{$a$} & \textbf{$v_1$--$v_3$} \\
\midrule
At about what time did \textbf{C} start $\bm{\tau}$ on $\bm{S}$? &
$\{\, e.\mathit{start} \mid e \in E_S,\ e.\mathit{act} = \tau \,\}$ &
\texttt{SELECT start FROM $E_S$ WHERE act = $\tau$} &
13:32 & start times of other episodes that day \\
Which of the following did \textbf{C} use $\bm{S}$? &
$\{\, o \mid e \in E_S,\ o \in e.\mathit{obj} \,\}$ &
\texttt{SELECT DISTINCT obj FROM $E_S$} &
ludo board & objects not used in $S$ \\
On how many different days did \textbf{C} do this $\bm{S}$: $\bm{\tau}$? &
$\bigl|\{\, e.\mathit{day} \mid e \in E_S,\ e.\mathit{act} = \tau \,\}\bigr|$ &
\texttt{SELECT COUNT(DISTINCT day) FROM $E_S$ WHERE act = $\tau$} &
1 & adjacent counts \\
On which of these days did \textbf{C} $\bm{\tau}$ much later than usual $\bm{S}$? &
$\{\, e.\mathit{day} \mid e \in E_S,\ e.\mathit{act} = \tau,$ \newline $\phantom{\{\,} e.\mathit{start} - \mathit{usual}(\tau) \geq 75\,\text{min} \,\}$ &
\texttt{SELECT day FROM $E_S$ WHERE act = $\tau$ AND start - usual($\tau$) >= 75 min} &
Wed, Apr 23 & days near the usual time \\
\bottomrule
\end{tabularx}
\vspace{-10pt}
\end{table*}

\paragraph{Step 1: Question composition.}
Each question $q$ is a template $T$ applied to a scope $S$ and a target $\tau$:
\[
q = T(S, \tau).
\]
The \textbf{\textit{scope}} $S$ is the period the question covers: a day, a week, or all days up to a given day or week.
Within-day and cross-day questions state it by calendar dates (\eg, ``on Monday, July 14''), whereas routine and deviation questions refer to it as a wearer would (\eg, ``so far'').
To reflect how a smart-glasses assistant is used in daily life, where the wearer asks about past events at an arbitrary moment while recording continues, questions are placed within the video stream rather than at the end of the video.
Each question is posed at a random time after its scope ends, so that the scope lies entirely within the history observed before the question.

The \textbf{\textit{target}} $\tau$ is the activity, object, or food the question asks about (\eg, \emph{cycling}, \emph{frying pan}, \emph{ice cream}), or a daily anchor such as a meal or the start of work.

The \textbf{\textit{template}} $T$ is a fixed question pattern with slots for $S$ and $\tau$ (Table~\ref{tab:supp_templates}).
\textbf{\textit{Within-day}} and \textbf{\textit{Cross-day}} questions share four types (\emph{what}, \emph{when}, \emph{order}, \emph{count}), while \textbf{\textit{Routine}} and \textbf{\textit{Deviation}} questions use \emph{pattern} and \emph{anomaly} types that span several days, optionally only working days or days off.
Filled templates often read awkwardly (\eg, ``On which day did C do this: making coffee?''), so an LLM (GPT-6.1-Terra) rewrites them into natural English, leaving the options and the answer unchanged.

\paragraph{Step 2: Answers and distractors.}
The answer to each question is computed from the episode descriptions rather than by a model.
Each template $T$ comes with a rule $R_T$ that acts like a query over these descriptions: given the episodes $E_S$ within the scope $S$ and the target $\tau$, it returns the values that correctly answer the question.
For example, for ``At about what time did C start $\tau$ on $S$?'', $R_T$ returns the start time of the $\tau$ episode in $S$.
The answer $a$ is drawn from these values, and three distractors $v_1, v_2, v_3$ of the same kind as the answer (\eg, other foods for a food question, other clock times for a time question) are drawn from outside them:
\[
a \in R_T(E_S, \tau), \qquad v_1, v_2, v_3 \notin R_T(E_S, \tau).
\]
An answer is thus either an item from the four fields or a time, day, or count; Table~\ref{tab:supp_rules} gives more examples.
The episodes from which the answer is computed are kept as the question's evidence; their time spans are the evidence intervals used in Secs.~\ref{sec:appendix_baselines} and \ref{sec:sup_analysis}.

Three constraints keep the options unambiguous.
(1)~No two options have similar labels (text-embedding cosine similarity $\geq 0.70$\footnote{Labels are embedded with Qwen3-Embedding-0.6B, and similarity is the cosine between the embeddings.}), so that, \eg, \emph{making coffee} and \emph{preparing espresso} never appear together.
(2)~Distractors of \emph{what} questions come from episodes of the same activity category as the answer (work, meal, household, or leisure), so that the answer cannot be found by elimination.
(3)~For ordered options (times, days, counts), the rank of the answer among the four is drawn at random, so that the earliest, latest, or middle option is not a cue.

Routine and deviation questions first require defining \textbf{\textit{what is usual}} and \textbf{\textit{what departs from it}}.
A \textbf{\textit{routine}} is a value of the target that holds on most days of the scope, such as the time C starts work: at least 60\% of the days must fall within 45 minutes of it.
We write $\mathit{usual}(\tau)$ for this value.
A \textbf{\textit{deviation}} is a day whose value is far from $\mathit{usual}(\tau)$.
In deviation questions, the deviating day is the answer, and the distractors are days whose values are close to $\mathit{usual}(\tau)$.
These are defined on what is observed in the video, so deviation questions cover not only the scheduled deviations of Sec.~\ref{sec:sup_schedule} but also days whose timing departs far from the usual.

\paragraph{Step 3: Question selection.}
The templates yield far more candidates than needed.
After quality assurance (Sec.~\ref{sec:sup_quality}), about 200 questions per profile are selected from the remaining pool, giving 1{,}000 questions in total.
Selection follows two criteria:
(1)~the number of questions is balanced across categories, types, and scopes, and
(2)~within each category, questions answered correctly least often without the video are chosen first.
Table~\ref{tab:supp_stat} gives the resulting number of questions per profile and category.

\begin{table*}[p]
\centering
\footnotesize
\caption{\textbf{All question templates in \ours{}, with an example from the benchmark.} \textbf{C}: camera wearer, $\bm{S}$: scope, $\bm{\tau}$: target, $D$: working days or days off, $d$: a day, $\rho$: routine value. Answers in parentheses; \#: number of questions.}
\label{tab:supp_templates}
\renewcommand{\arraystretch}{0.88}
\newcommand{\rowsep}{\arrayrulecolor{black!15}\specialrule{0.3pt}{0.3pt}{0.3pt}\arrayrulecolor{black}}
\begin{tabularx}{\textwidth}{@{}l>{\raggedright\arraybackslash\hsize=0.86\hsize}X>{\raggedright\arraybackslash\hsize=1.14\hsize}Xr@{}}
\toprule
\textbf{Type} & \textbf{Template} & \textbf{Example} & \textbf{\#} \\
\midrule
\rowcolor{black!6}\multicolumn{4}{@{}l}{\textbf{Within-day}} \\
What & Which of the following did \textbf{C} do / use / eat, drink or prepare $\bm{S}$? \newline In which of the following places was \textbf{C} $\bm{S}$? & Which of the following did C use on Sunday, May 4? (\textit{metal scraper}) & 165 \\
\rowsep
When & At about what time did \textbf{C} start $\bm{\tau}$ $\bm{S}$? & At about what time did C start cycling on Sunday, July 20? (\textit{13:32}) & 161 \\
\rowsep
Order & Which of the following did \textbf{C} do first / most recently $\bm{S}$? & Which of the following did C do first on Saturday, July 12? (\textit{hiking on a trail}) & 13 \\
\rowsep
Count & How many separate stretches of the video $\bm{S}$ show \textbf{C} $\bm{\tau}$? & How many separate stretches of the video on Saturday, August 2 show C washing dishes? (\textit{2}) & 4 \\
\addlinespace[1pt]
\rowcolor{black!6}\multicolumn{4}{@{}l}{\textbf{Cross-day}} \\
What & Which of the following did \textbf{C} do / use / eat, drink or prepare $\bm{S}$? \newline In which of the following places was \textbf{C} $\bm{S}$? & Which of the following did C use during the week of July 7 to July 13? (\textit{ludo board}) & 134 \\
\rowsep
Count & On how many different days did \textbf{C} do this $\bm{S}$: $\bm{\tau}$? & On how many different days did C cycle during the week of July 7 to July 13? (\textit{1}) & 106 \\
\rowsep
Order & Which of the following did \textbf{C} do first / most recently $\bm{S}$? & Which of the following did C do first during the week of July 21 to July 27? (\textit{carving wood}) & 52 \\
\rowsep
When & On which day did \textbf{C} do this $\bm{S}$: $\bm{\tau}$? & On which day during the week of April 14 to April 20 did C play guitar? (\textit{Tuesday, April 15}) & 17 \\
\rowsep
 & Counting $\bm{S}$, on which day did \textbf{C} do this for the most recent time: $\bm{\tau}$? & From Monday, July 7 through Tuesday, July 29, on which day did C most recently play golf? (\textit{Saturday, July 19}) & 15 \\
\rowsep
 & Counting $\bm{S}$, on which day did \textbf{C} do this for the first time: $\bm{\tau}$? & From Monday, July 7 up to and including Wednesday, July 30, on which day did C first prepare salads? (\textit{Monday, July 7}) & 4 \\
\addlinespace[1pt]
\rowcolor{black!6}\multicolumn{4}{@{}l}{\textbf{Routine}} \\
Pattern & Apart from work, which of the following did \textbf{C} do on most $D$ $\bm{S}$? & Which of the following did C do on most days off so far? (\textit{eating a meal}) & 38 \\
\rowsep
 & Around what time did \textbf{C} usually $\bm{\tau}$ $\bm{S}$? \newline On $D$ $\bm{S}$, around what time did \textbf{C} usually start doing this: $\bm{\tau}$? & Around what time did C usually start work so far? (\textit{7:00 a.m.}) & 35 \\
\rowsep
 & On most $D$ $\bm{S}$, what was the first / last thing \textbf{C} is seen doing? & On most days off so far, what is the first thing C is seen doing? (\textit{playing games}) & 20 \\
\rowsep
 & In what kind of place did \textbf{C} usually have $\bm{\tau}$ (a meal) $\bm{S}$? & In what kind of place did C usually have lunch so far? (\textit{restaurant dining area}) & 14 \\
\rowsep
 & Which of the following did \textbf{C} do on the most / fewest days $\bm{S}$? & Which of the following did C do on the most days so far? (\textit{carving wood}) & 18 \\
\rowsep
 & In which part of the day did \textbf{C} usually do this $\bm{S}$: $\bm{\tau}$? & So far, what part of the day did C usually build Lego? (\textit{the morning}) & 10 \\
\rowsep
 & On $D$ $\bm{S}$, which meal is \textbf{C} most often seen having? & Which meal is C most often seen having on working days so far? (\textit{dinner}) & 4 \\
\rowsep
 & On which day of the week did \textbf{C} most often do this $\bm{S}$: $\bm{\tau}$? & On which day of the week did C most often exercise at the gym so far? (\textit{Tuesday}) & 3 \\
\rowsep
 & In a typical week $\bm{S}$, on how many days did \textbf{C} do this: $\bm{\tau}$? & So far, on how many days in a typical week did C build Lego? (\textit{1}) & 1 \\
\addlinespace[1pt]
\rowcolor{black!6}\multicolumn{4}{@{}l}{\textbf{Deviation}} \\
Anomaly & On which of these days did \textbf{C} $\bm{\tau}$ much earlier / later than usual $\bm{S}$? & On which of these days did C start work much later than usual so far? (\textit{Wednesday, April 23}) & 57 \\
\rowsep
 & $d$ was a weekday on which \textbf{C} did not go to work. Which of the following did \textbf{C} do that day? & C did not go to work on Tuesday, July 22. Which of the following did C do that day? (\textit{playing cards}) & 36 \\
\rowsep
 & On which of these $D$ did \textbf{C} do this, which \textbf{C} did on few $D$ $\bm{S}$: $\bm{\tau}$? & So far, C played golf on few days off. On which of these days off did C play golf? (\textit{Saturday, July 12}) & 25 \\
\rowsep
 & On which of these weekdays did \textbf{C} not go to work $\bm{S}$? & On which of these weekdays so far did C not go to work? (\textit{Thursday, July 10}) & 17 \\
\rowsep
 & On most $D$ $\bm{S}$, \textbf{C} is seen doing this: $\rho$. On which of these $D$ is that not seen? & C is seen cycling on most days off so far. On which of these days off is C not seen cycling? (\textit{Thursday, July 10}) & 15 \\
\rowsep
 & On most $D$ $\bm{S}$, the first / last thing \textbf{C} is seen doing was this: $\rho$. On which of these $D$ was it something else? & On most days off so far, the first thing C is seen doing is playing games; on which of these days off was it something else? (\textit{Saturday, July 19}) & 11 \\
\rowsep
 & On $D$ $\bm{S}$, \textbf{C} is usually seen having $\rho$ rather than $\bm{\tau}$. On which of these $D$ is \textbf{C} seen having $\bm{\tau}$? & On working days so far, C is usually seen having dinner rather than lunch. On which of these working days is C seen having lunch? (\textit{Thursday, July 24}) & 10 \\
\rowsep
 & \textbf{C} usually had $\bm{\tau}$ (a meal) in this kind of place $\bm{S}$: $\rho$. On which of these days did \textbf{C} have $\bm{\tau}$ somewhere else? & So far, C usually had lunch in a restaurant dining area. On which of these days did C have lunch somewhere else? (\textit{Monday, July 7}) & 8 \\
\rowsep
 & On most $D$ $\bm{S}$, the first / last thing \textbf{C} is seen doing was this: $\rho$. What was it on $d$ instead? & So far, the first thing C is seen doing on most days off is eating a meal. What is C first seen doing on Thursday, July 31 instead? (\textit{cleaning the sink}) & 7 \\
\bottomrule
\end{tabularx}
\end{table*}
\clearpage

\subsection{Quality Assurance}
\label{sec:sup_quality}
We check the captions and the questions in turn, each first automatically and then by human annotators.

\begin{table}[h]
\centering
\small
\caption{Questions per profile and category.}
\label{tab:supp_stat}
\resizebox{\columnwidth}{!}{%
\begin{tabular}{@{}lrrrrr@{}}
\toprule
Profile & Within-day & Cross-day & Routine & Deviation & Total \\
\midrule
Barista       & 77 & 46 & 20 & 36 & 179 \\
Truck driver  & 66 & 84 & 29 & 30 & 209 \\
Cook          & 66 & 62 & 40 & 40 & 208 \\
Office worker & 68 & 71 & 13 & 40 & 192 \\
Carpenter     & 66 & 65 & 41 & 40 & 212 \\
\midrule
Total         & 343 & 328 & 143 & 186 & 1{,}000 \\
\bottomrule
\end{tabular}}
\end{table}

\paragraph{Caption quality.}
We check that the episode labels match what the frames show.\\
\textbf{\textit{(1) Label verification.}} Captions are produced from short segments and may miss or misname what appears in an episode.
GPT-6.1-Terra therefore views the frames of each episode again and, for each activity label and each object, food, and place label that recurs across days, marks whether it is visible, not visible, or unclear in that episode.\\
\textbf{\textit{(2) Human check.}} Human annotators checked a sample of 100 episodes, 20 per profile spread over the 28 days.
For each episode, they watched its video and marked each of its labels (activities, objects, foods, and place) as correct, incorrect, or undecidable
(Fig.~\ref{fig:sup_heval_caption}).
97.0\% of the labels were judged correct.

\paragraph{Question quality.}
We check that each question has exactly one correct option and cannot be answered without the video.\\
\textbf{\textit{(1) Option verification.}} Captions can miss what appears in the video, so a distractor may in fact be correct.
A question is therefore kept only if both the captions and the label verification above agree that its answer appears in the scope and that its distractors do not.\\
\textbf{\textit{(2) Blind filtering.}} A question answerable from common sense or from the question's structure does not test memory.
A language model not used in generation (DeepSeek-V4-Flash) therefore answers each question without the video or any information about the wearer, three times in each of two formats.
In the \emph{multiple-choice} format, the options are reshuffled in each run.
In the \emph{open-ended} format, the model gives a short free-form answer without the options, and GPT-6.1-Terra grades it against the true answer.
A question is removed if it is answered correctly at least twice in either format.\\
\textbf{\textit{(3) Human check.}} Human annotators checked the options of all questions in a web interface (Fig.~\ref{fig:sup_heval_qa}) showing the question, its options, and the video of its scope.

Five annotators each checked 200 questions.
For routine and deviation questions, which span many days, the interface shows the day-by-day timeline instead of the video.
Annotators marked whether the answer is correct and whether each distractor is wrong.
97.8\% of answers and 97.3\% of distractors were correct, and 91.0\% of questions had all four options correct; flagged options were revised.

%% file: section/suppl/c_implementation.tex
\section{Evaluation Details}
\subsection{Evaluation Settings}
\label{sec:sup_eval}
These settings are shared by all methods; method-specific settings are given in Sec.~\ref{sec:appendix_baselines}.

\paragraph{Streaming protocol.}
For each profile, the 28 daily videos are concatenated into a single 1\,fps stream, with gaps without video skipped.
Each question is attached to a timestamp in this stream (Sec.~\ref{sec:sup_qa}), and a method may use only the frames before it.
Online methods update their memory as frames arrive and answer each question when its timestamp is reached, whereas offline methods receive the question together with all frames observed up to its timestamp.

\paragraph{Visual input.}
Frames are taken from the rendered videos at $512{\times}512$ pixels.
The date and time overlay is kept, so that models can read when each frame was recorded.
Methods that pass frames to the answering model use at most 64 frames in temporal order, about 21k visual tokens for Qwen2.5-VL-7B.

\paragraph{Answering model.}
Unless a method uses its own trained model, all methods answer with Qwen2.5-VL-7B-Instruct with greedy decoding.
The model receives the selected frames followed by the question and its four options.
For Table~\ref{tab:backbone}, the same setting is repeated with LLaVA-OneVision-7B, InternVL3.5-8B, and Qwen2.5-VL-32B in place of Qwen2.5-VL-7B.

\paragraph{Accuracy.}
Multiple-choice accuracy depends on the position of the correct option.
Each question is therefore asked four times with the options rotated by one position each time, so that the correct option appears once in each position, and accuracy is averaged over the four runs (chance: 25\%).

\subsection{Baselines}
\label{sec:appendix_baselines}

We group the baselines by when they access the video history and how they retain information. Offline methods select evidence from the observed history after receiving a question, whereas online methods update their memory as frames arrive without knowing future questions. All methods use only observations preceding the question timestamp.

\paragraph{Reference points.}
We include two reference settings to assess the role of visual evidence.
(1) \textit{No video} answers using only the question and its four answer options, without any video frames or generated captions.
(2) \textit{GT evidence} directly accesses the annotated evidence intervals, eliminating the need for evidence localization. We allocate up to 64 frames across evidence-bearing days and uniformly sample within each day's evidence intervals.

\paragraph{Offline.}
These methods access the entire observed history up to the question timestamp before selecting frames.
(1) \textit{Uniform} selects up to 64 evenly spaced frames from the observed history without considering the question.
(2) \textit{AKS}~\cite{tang2025adaptive} balances question relevance and temporal coverage, using CLIP ViT-B/32 to compute question--frame similarities and select up to 64 frames.
(3) \textit{VideoTree}~\cite{wang2025videotree} hierarchically clusters frames, captions representative frames, and expands clusters based on their relevance to the question. We use EVA-CLIP-8B features extracted at 10-second intervals to reduce clustering costs and select up to 64 frames for answering.

\paragraph{Online.}
These methods process the video stream causally as frames arrive, without access to future questions. We divide them into three groups according to their memory capacity and whether their memory mechanism is learned.

\begin{itemize}

\item \textbf{\textit{Unbounded memory.}}
\textit{EgoRAG}~\cite{yang2025egolife} maintains hierarchical textual memory by generating captions for 30-second clips and aggregating them into 10-minute, hourly, and daily summaries. At question time, it identifies a relevant day and time range, retrieves matching caption sentences, and answers using frames from at most three retrieved clips. All stages use Qwen2.5-VL-7B, and memory grows with the observed history. EgoRAG gives no answer when retrieval finds no clip in the time range it selects (about 15\% of runs); these count as wrong.

\item \textbf{\textit{Fixed-budget memory.}}
These methods maintain bounded memory without additional training, using Qwen2.5-VL-7B for answering.
(1) \textit{SimpleStream}~\cite{shen2026simple} retains the four most recent frames using a sliding window, following its original configuration, while \textit{FIFO} extends the same strategy to a 64-frame buffer.
(2) \textit{Reservoir}~\cite{vitter1985random} uses Algorithm R to maintain a uniform random sample of up to 64 frames from the observed stream, independently of the questions.
(3) \textit{FluxMem}~\cite{xie2026fluxmem} maintains compressed visual memory through temporal adjacency selection and spatial domain consolidation, progressively reducing redundant visual tokens as the stream grows. We apply its training-free compression under a fixed 2 GiB memory budget.

\item \textbf{\textit{Trained memory.}}
These methods employ learned memory mechanisms and operate with their own models.
(1) \textit{StreamForest-7B}~\cite{zeng2026streamforest} organizes historical observations into a persistent hierarchical event memory while retaining a fine-grained short-term perception window. We evaluate its 7B checkpoint with a 1 fps input stream and a 64 MiB memory budget.
(2) \textit{StreamTTT-4B}~\cite{chen2026streamttt} combines a sliding-window key--value cache for recent observations with long-term memory stored in online-updated fast weights. We evaluate its 4B model under a 2 GiB memory budget, preserving the memory state across question timestamps.

\end{itemize}

\subsection{Analysis Settings}
\label{sec:sup_analysis}
The analyses of Sec.~\ref{sec:analysis} use the setting of Sec.~\ref{sec:sup_eval} with a single run.

\paragraph{Evidence retention.}
A question counts as \emph{retained} for a method if at least one frame passed to the answering model lies inside an annotated evidence interval, and as \emph{missed} otherwise.

\paragraph{Date range and Evidence days.}
Both settings keep the 64 frames of Uniform and change only where they are sampled from: evenly over the days of the period stated in the question (\emph{Date range}), or evenly over the days that contain the evidence (\emph{Evidence days}).

\paragraph{Day descriptions.}
At the end of each week, Qwen2.5-VL-32B describes each earlier day from the 64 frames a method selects for it (Prompt~8).
For Uniform, Reservoir, and AKS, we repeat this with 128 frames and report their average (dotted line in Fig.~\ref{fig:diary} of the main paper).

Claude Sonnet~5.5 compares each description with the activities of that day (Prompts~9 and~10).
\emph{Recall} is the share of the day's activities that the description mentions, and \emph{Precision} is the share of the activities it mentions that happened on that day rather than on another day.

%% file: section/suppl/d_analysis.tex
\section{Additional Analysis}
\label{sec:sup_experiments}

All experiments use the setting of Sec.~\ref{sec:sup_eval}, with a single run instead of four runs with rotated options, except in Secs.~\ref{sec:sup_option} and~\ref{sec:sup_profile}.


\subsection{FIFO Window}
FIFO keeps the last 64 seconds before the question, one frame per second.
To see how far back such a recent memory has to reach, we widen its window to one or three hours while keeping 64 frames, storing one frame every 56 or 169 seconds (Table~\ref{tab:supp_window}).
With a three-hour window, FIFO exceeds Uniform over the whole history on within-day questions but stays below it on cross-day and routine questions.
Most within-day questions (64\%) have their evidence in the last three hours of the stream, whereas questions about other days need a memory that spans many days.

\begin{table}[!ht]
\centering
\small
\caption{\textbf{FIFO window.} Accuracy (\%) of FIFO with 64 frames over windows of different length, and of Uniform over the whole history (single run).}
\label{tab:supp_window}
\setlength{\tabcolsep}{4pt}
\begin{tabular}{@{}lccccc@{}}
\toprule
\multirow{2}{*}{Memory} & \multicolumn{4}{c}{Category} & \multirow{2}{*}{Overall} \\
\cmidrule(lr){2-5}
 & Within & Cross & Routine & Deviation & \\
\midrule
Uniform (all) & 41.1 & \textbf{36.0} & \textbf{43.4} & 26.9 & 37.1 \\
\midrule
\multicolumn{6}{@{}l}{\textit{FIFO window}} \\
64 s (default) & 29.2 & 30.2 & 30.8 & 26.9 & 29.3 \\
1 h & 39.1 & 33.8 & 32.9 & 29.0 & 34.6 \\
3 h & \textbf{49.6} & 34.1 & 37.8 & \textbf{33.3} & \textbf{39.8} \\
\bottomrule
\end{tabular}
\vspace{-6pt}
\end{table}

\subsection{Option Order}
\label{sec:sup_option}
Qwen2.5-VL prefers later options (Table~\ref{tab:supp_runs}): without video, it picks A for only 7\% of questions and C or D for 72\%, and the preference weakens but remains when frames are given.
Across the four runs, the correct answer is placed at each position once, so averaging cancels this preference.
The standard deviation across runs is at most 1.0 point, but per question, about a quarter of the outcomes of memory methods and 40\% of those without video change between correct and wrong with the option order.
Part of the correct answers in a single run thus comes from where the correct option is placed.
No video falls below chance because selection favors questions that a text-only model answers wrongly (Sec.~\ref{sec:sup_qa}).

\begin{table}[!ht]
\centering
\small
\caption{\textbf{Option position.} Over the four runs with rotated options: mean and standard deviation of overall accuracy (\%), share of questions with the same outcome in all four runs (\emph{Same}), and share of answers choosing each option.}
\label{tab:supp_runs}
\setlength{\tabcolsep}{4.5pt}
\begin{tabular}{@{}lccccccc@{}}
\toprule
\multirow{2}{*}{Method} & \multirow{2}{*}{Mean} & \multirow{2}{*}{SD} & \multirow{2}{*}{Same} & \multicolumn{4}{c}{Choice (\%)} \\
\cmidrule(l){5-8}
 & & & & A & B & C & D \\
\midrule
GT evidence & 77.7 & 0.9 & 85 & 21 & 25 & 27 & 27 \\
No video & 20.7 & 1.0 & 60 & 7 & 21 & 38 & 34 \\
\midrule
Uniform & 37.1 & 0.3 & 74 & 21 & 23 & 28 & 28 \\
AKS & 43.4 & 0.8 & 76 & 21 & 24 & 28 & 27 \\
VideoTree & 37.4 & 0.4 & 77 & 21 & 24 & 28 & 27 \\
SimpleStream & 29.2 & 0.4 & 78 & 20 & 25 & 27 & 27 \\
FIFO & 29.9 & 0.4 & 76 & 18 & 24 & 28 & 30 \\
Reservoir & 36.4 & 0.9 & 74 & 20 & 24 & 28 & 28 \\
\bottomrule
\end{tabular}
\end{table}

\subsection{Forgetting over Days}
\label{sec:sup_retention}
\begin{figure}[!ht]
\centering
\includegraphics[width=0.8\linewidth]{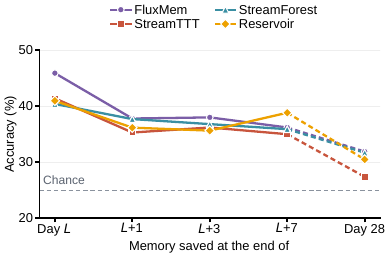}
\caption{\textbf{Forgetting over days.} Accuracy (\%) when each question is asked again at the end of day $L$, the last day it covers, $x$ days later ($L{+}x$), and the last day of the video (day 28).}
\vspace{-10pt}
\label{fig:supp_retention}
\end{figure}

Streaming memory methods keep updating their memory as the stream continues, so evidence that is available right after it is observed may be lost later.
To measure this, we save the memory of each streaming method at the end of the last day $L$ that a question covers and of later days, and ask the question again from each saved state (Fig.~\ref{fig:supp_retention}).
All methods lose accuracy as later days enter the memory, most sharply on the first day after the evidence for FluxMem and StreamTTT, and StreamForest loses the least.
A memory that holds the evidence at the end of its day thus does not keep it for questions asked days later.

\subsection{Deviation Questions by Profile}
\label{sec:sup_profile}
The five profiles differ in how often their days deviate (Table~\ref{tab:supp_config}), so we break deviation accuracy down by profile (Table~\ref{tab:supp_profile}).
With the evidence frames given, accuracy does not fall as deviations become more frequent: it ranges from 50.6\% to 72.5\% and is highest for the carpenter, the least regular profile.
In contrast, the four methods whose frames span the whole history reach 35.8--47.5\% for the two most regular profiles but only 16.9--30.6\% for the other three, around chance.
The drop therefore appears only when the evidence has to be found in the history.
The methods that answer from recent frames or retrieved clips do not show this split consistently, and neither do the other question categories.
Since the profiles also differ in their videos, this comparison does not isolate the effect of the deviation rate (Sec.~\ref{sec:sup_limitations}).

\begin{table}[H]
\centering
\footnotesize
\setlength{\tabcolsep}{6pt}
\caption{\textbf{Deviation accuracy (\%) by profile.} Profiles are ordered by deviation rate (in parentheses) and have 36, 30, 40, 40, and 40 deviation questions. Accuracy is averaged over four runs with rotated options.}
\label{tab:supp_profile}
\begin{tabular}{lccccc}
\toprule
 & Barista & Truck & Cook & Office & Carp. \\
Method & (0.05) & (0.10) & (0.15) & (0.35) & (0.55) \\
\midrule
GT evidence & 64.6 & 67.5 & 71.2 & 50.6 & 72.5 \\
No video    & 25.7 & 14.2 & 22.5 & 20.0 & 17.5 \\
\midrule
\rowcolor{black!6}\multicolumn{6}{l}{\textbf{Frames from the whole history}} \\
Uniform   & 45.1 & 45.8 & 18.8 & 16.9 & 18.8 \\
AKS       & 37.5 & 47.5 & 30.6 & 24.4 & 23.1 \\
VideoTree & 38.9 & 35.8 & 21.2 & 25.0 & 18.8 \\
Reservoir & 38.2 & 42.5 & 22.5 & 23.8 & 24.4 \\
\midrule
\rowcolor{black!6}\multicolumn{6}{l}{\textbf{Recent frames or retrieved clips}} \\
FIFO         & 42.4 & 27.5 & 20.6 & 22.5 & 29.4 \\
SimpleStream & 34.0 & 20.8 & 21.2 & 23.1 & 30.6 \\
EgoRAG       & 15.3 & 20.8 & 24.4 & 16.2 & 30.0 \\
\bottomrule
\end{tabular}
\end{table}


\section{Prompts and Annotation Interface}
\label{sec:sup_prompts_ui}
\subsection{Prompt Templates}
\label{sec:appendix_prompts}

We show example prompts for video textualization
(Sec.~\ref{sec:sup_textualization}), quality assurance
(Sec.~\ref{sec:sup_quality}), model evaluation
(Sec.~\ref{sec:sup_eval}), and the day descriptions
(Sec.~\ref{sec:sup_analysis}).
The episode descriptions from textualization feed into the question templates
in Sec.~\ref{sec:sup_qa}.
Each template defines how to pick the answer and the distractors.
An LLM (GPT-6.1-Terra) then rewrites the filled-in question in natural English, keeping
the options and the correct answer unchanged. Placeholders such as \texttt{\{n\}} are filled in at runtime.
Video frames are supplied separately.

\subsubsection{Video Textualization}

\paragraph{Segment Captioning (Schema Pass).}
We ask a VLM (GPT-6.1-Terra) to list visible facts in sampled 20-second segments and assign a type to each fact. These descriptions inform the choice of answer fields for the extraction pass.

\begin{promptbox}{Prompt 1. Segment Captioning (Schema Pass)}
These {n} frames are from one {n}-second stretch (in time order, one frame per second) of a first-person video recorded by a camera worn by a person, called C. There is no sound.

List what can be seen in this stretch as separate facts: one fact per entry, each a single short English statement that is literally visible in the frames (no guesses about purpose, feelings or what happens outside the frames). Cover every kind of information that is present, including background details and anything that changes during the stretch. State each fact once; do not pad the list, and stop when nothing new is left (at most 60 facts).

For every fact also give "type": a short name, in your own words, for the kind of information the fact is. Use the same type name for facts of the same kind. No list of types is given; name them as you see fit.

Return JSON:
{"facts": [{"type": "...", "content": "..."}, ...]}
\end{promptbox}

\paragraph{Segment Captioning (Extraction Pass).}
For every 20-second segment, a VLM (Qwen3-VL-32B-Instruct) extracts the four answer fields defined in the schema pass: activity, main object, food, and place. It records overlays and other footage artifacts in a separate field.

\begin{promptbox}{Prompt 2. Segment Captioning (Extraction Pass)}
These {n} frames are from one {n}-second stretch (in time order, one frame per second) of a first-person video recorded by a camera worn by person C. There is no sound. C's own hands or arms may appear.

Describe only what is visible, literally and specifically, in English. Do not guess purpose, feelings or anything outside the frames. Text or graphics drawn on top of the picture (date or time stamps, subtitles, logos, blurred regions) are not part of the scene: report them only under footage. Keep every value short. Output JSON:

- activity: what C is doing during this stretch, in one sentence: the activity as a whole and what it is done to or with, not every hand movement.

- main_objects: the things C mainly holds, uses or works on (tool, utensil, device, the piece being made, cut, cleaned or carried, a vehicle C operates): name = specific noun; look = colour, material, state. Most important first, at most 3. Empty list if C handles nothing.

- food_drink: food and drink that C is eating, drinking, preparing or has directly in front of them: what = what it is; state = raw, sliced, cooking, plated, half eaten and so on. At most 4. Empty list if none.

- place: where C is: the kind of place (kind of room, venue, vehicle or outdoor area) and one or two fixed features that tell it apart.

- footage: anything drawn on top of the picture rather than being in the scene: a date or time stamp (quote it), subtitles, logos, watermarks, blurred or covered regions, black frames. Empty list if none.
\end{promptbox}

\paragraph{Episode Consolidation (Summarization).}
Given the captions for the 20-second segments in one scheduled clip (an episode), an LLM (GPT-6.1-Terra) summarizes activities and other details that persist across segments. A subsequent label-linking step standardizes names across episodes.

\begin{promptbox}{Prompt 3. Episode Consolidation (Summarization)}
Below are automatic descriptions of consecutive 20-second pieces of one continuous stretch of first-person video (camera worn by person C). They were written piece by piece by a vision model and contain mistakes in details (a tool or a dish is sometimes named wrongly, a detail appears in one piece only). Report only what is stable across pieces; ignore anything that appears in just one or two pieces.

In the person's timetable this stretch is planned as: "{label}" (slot kind: {role}). The plan may not match the footage.

Pieces ({n}; index, clock time, then the description):
{lines}

Return JSON:
- activity: what C mainly does in this stretch, as a short phrase (verb + what it is done to or with).

- activities: the distinct things C does that each last at least 3 pieces (about a minute), in time order: what = short phrase; first, last = index of the first and last piece. A single entry if C does one thing throughout.

- objects: things C holds, uses or works on in at least 3 pieces. name = one specific noun phrase; merge different wordings of the same thing and prefer the wording used most often; pieces = in how many pieces it appears. Most frequent first, at most 8.

- food: food or drink that C eats, drinks or prepares in at least 3 pieces: what, pieces. Most frequent first, at most 8. Empty list if none.

- place_kind: the kind of place, in a few words. place_features: one or two fixed features that the pieces mention consistently.

- label_en: the planned label in English. label_fits: "yes" if the descriptions agree with the planned label, "partly" if only some of the stretch does, "no" if they describe something else. note: one short sentence saying what differs (empty string when label_fits is "yes").
\end{promptbox}

\subsubsection{Quality Assurance}

\paragraph{Label Verification.}
For each candidate activity, object, food, or place label, a VLM (GPT-6.1-Terra) checks the episode frames and marks the label as visible, not visible, or unclear. These judgments are used alongside the captions to verify the answer options.

\begin{promptbox}{Prompt 4. Label Verification}
These {n} frames are from one continuous stretch of a first-person video recorded by camera worn by person C, in time order, one frame every {step} seconds.

List A, activities. For each one, is C seen doing it at any point in this stretch? "yes" = clearly shown, "no" = not shown, "unclear" = cannot tell from these frames.
{acts}

List B, things. For each one, is it clearly there in this stretch (a food or drink that C eats, drinks or prepares; a thing that C holds or uses; a kind of place that C is in)? Same three answers.
{items}

Judge only from the frames. Return JSON with one verdict per entry of each list by number.
\end{promptbox}

\paragraph{Blind Filtering (Open-Ended Answering).}
Blind filtering tests each question three times in each of two formats with a language model.
To avoid bias toward the models that generated the data, we use a model from a different family (DeepSeek-V4-Flash).
The multiple-choice trials use shuffled options. Prompts~5 and~6 show how we generate and grade the open-ended guesses. We discard a question if at least two of the three answers are correct in either format.

We run this prompt three times per question to obtain independent guesses without the video or answer options.

\begin{promptbox}{Prompt 5. Blind Filtering (Open-Ended Answering)}
This is a question about a 28-day first-person video recorded by a person called C. The dates in the video run from {d1} to {d28}. You cannot see the video. Give your single best guess as a short answer (a few words, a day, a time or a number) - do not refuse and do not explain.

{q}

Return JSON: 
{"guess": "..."}
\end{promptbox}

\paragraph{Blind Filtering (Open-Ended Answer Grading).}
An LLM (GPT-6.1-Terra) compares each guess with the reference answer using the matching rule for that answer type. For example, counts must match exactly, whereas clock times may differ by up to one hour.

\begin{promptbox}{Prompt 6. Blind Filtering (Open-Ended Answer Grading)}
A question about a video, its correct answer, and three guesses made without seeing the video. For each guess decide whether it matches the correct answer:

- a day matches only the same calendar day; a day of the week only the same day of the week; a part of the day only the same part

- a clock time matches if it is within one hour of the correct time

- a number matches only the same number

- an activity, object, food or place matches if it names the same thing, a near-synonym, or a more specific or more general wording of the same thing

Question: {q}
Correct answer: {a}
Guess 1: {g1}
Guess 2: {g2}
Guess 3: {g3}

Return JSON: 
{"match": [true or false for guess 1, guess 2, guess 3]}
\end{promptbox}

\subsubsection{Model Evaluation}

\paragraph{Shared Multiple-Choice Answering.}
For methods that use the shared answering model, we ask it to select one of four options and return the corresponding letter. As described in Sec.~\ref{sec:sup_eval}, we rotate the options across four runs and report the mean accuracy.

\begin{promptbox}{Prompt 7. Shared Multiple-Choice Answering}
{question}

Options:
A. {choice_A}
B. {choice_B}
C. {choice_C}
D. {choice_D}

Answer with only the capital letter of the correct choice.
\end{promptbox}

\subsubsection{Day Descriptions}

\paragraph{Day Description.}
Qwen2.5-VL-32B describes one day from the frames a method selects for it.

\begin{promptbox}{Prompt 8. Day Description}
The frames are from C's first-person video; each frame shows its date and time in the bottom-left corner. What did C do on {date} ({day})? Using only the frames dated {date}, summarize C's day as a short list of the different activities, each with the approximate time and place, and the objects or food involved. Name each activity once.
\end{promptbox}

\paragraph{Description Judging (Recall).}
An LLM (Claude Sonnet 5.5) marks which of the day's activities the description mentions.

\begin{promptbox}{Prompt 9. Description Judging (Recall)}
Below is a list of the activities C actually did on one day (from C's schedule), and a description of that day written by a model that watched some frames of C's video.
For each activity in the list, decide whether the description says that C did this activity: the same kind of activity, possibly with other wording or less detail. Places and objects may be paraphrased. Ignore activities in the description that are not in the list.

Activities:
{acts}

Description:
{text}

Return one boolean per activity, in list order.
\end{promptbox}

\paragraph{Description Judging (Precision).}
The same LLM marks which activities of other days the description claims for that day.

\begin{promptbox}{Prompt 10. Description Judging (Precision)}
Below is a description of one day of C's life, written by a model that watched some frames of C's video, followed by a list of activities. None of the listed activities actually happened on that day.
For each listed activity, decide whether the description says that C did this activity on that day: the same kind of activity, possibly with other wording or less detail. Ignore everything else in the description.

Description:
{text}

Activities:
{acts}

Return one boolean per activity, in list order.
\end{promptbox}

\subsection{Human Check Interface}
\label{sec:sup_human_ui}
\begin{figure*}[!ht]
\centering
\includegraphics[width=0.85\linewidth]{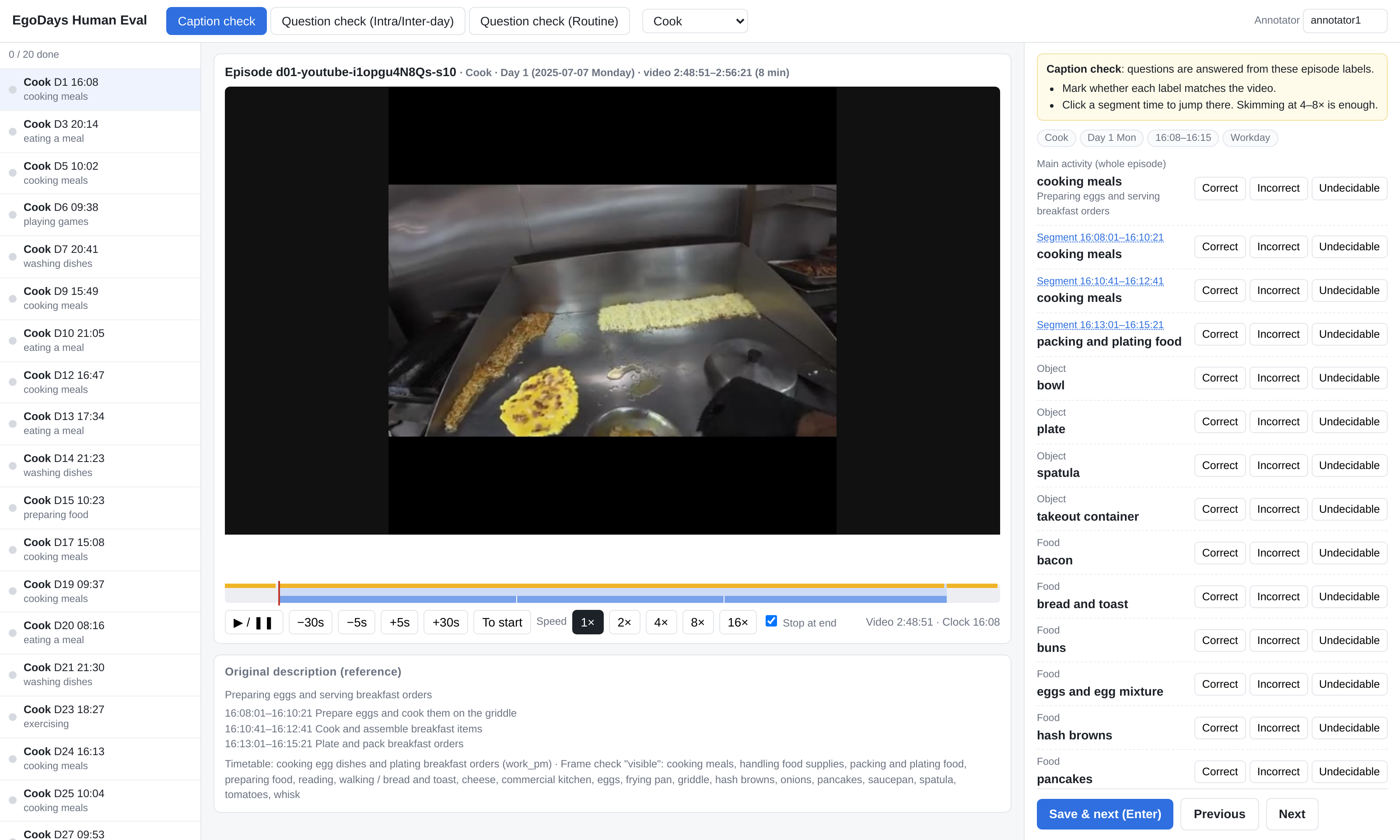}
\caption{\textbf{Caption check interface.} The right panel lists the episode's labels, each marked as correct, incorrect, or undecidable.}
\label{fig:sup_heval_caption}
\vspace{8pt}
\includegraphics[width=0.85\linewidth]{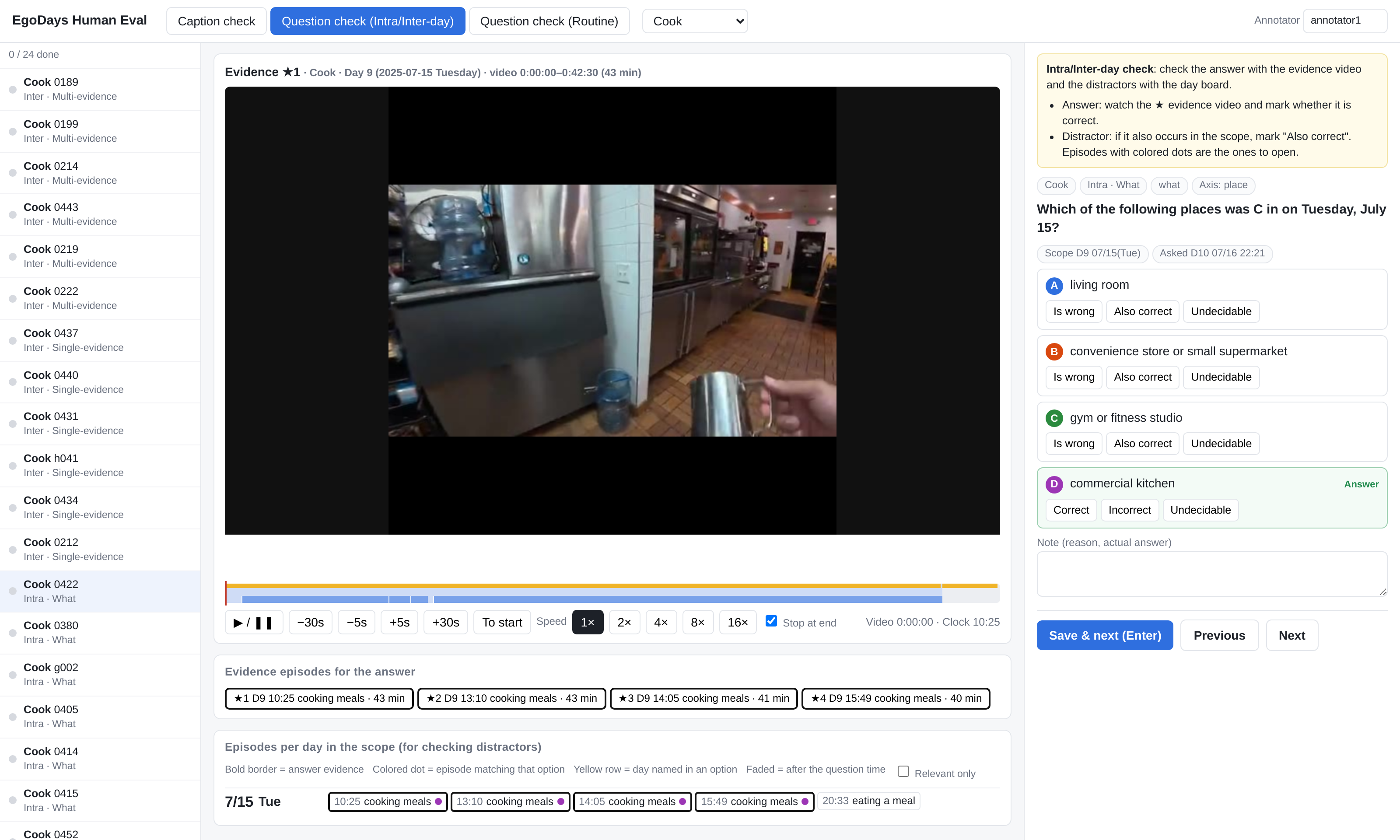}
\caption{\textbf{Question check interface.} The right panel shows the question and its options; annotators mark whether the answer is correct and whether each distractor is wrong.}
\label{fig:sup_heval_qa}
\end{figure*}

Figures~\ref{fig:sup_heval_caption} and~\ref{fig:sup_heval_qa} show the web interface used for the human checks in Sec.~\ref{sec:sup_quality}.
Annotators watch the video in the center and make their judgements in the right panel.

